\documentclass{article}

\usepackage{arxiv}

\usepackage[utf8]{inputenc} 
\usepackage[T1]{fontenc}    
\usepackage{hyperref}       
\usepackage{url}            
\usepackage{booktabs}       
\usepackage{amsfonts}       
\usepackage{nicefrac}       
\usepackage{microtype}      
\usepackage{lipsum}		
\usepackage{graphicx}
\usepackage{natbib}
\usepackage{doi}

\usepackage{amsmath,amsfonts}
\usepackage{algorithmic}
\usepackage{algorithm}
\usepackage{array}
\usepackage[caption=false,font=normalsize,labelfont=sf,textfont=sf]{subfig}
\usepackage{textcomp}
\usepackage{stfloats}
\usepackage{url}
\usepackage{verbatim}
\usepackage{graphicx}

\usepackage{multirow}

\usepackage{amssymb}
\usepackage{pifont}
\newcommand{\cmark}{\ding{51}}%
\newcommand{\xmark}{\ding{55}}%
\usepackage{adjustbox}

\title{Beyond Character Recognition: A Multi-Featured Handwriting Dataset for Demographic Attribute Analysis}

\date{} 					

\author{ \href{https://orcid.org/0000-0002-2018-2898}{\includegraphics[scale=0.06]{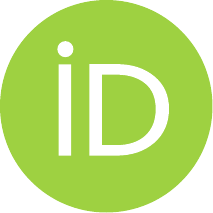}\hspace{1mm}Mehmet~Tutar}\thanks{Corresponding author.} \\
	General Directorate of Innovation and Educational Technologies\\
	Ministry of National Education \\
	Ankara, Türkiye\\
	\texttt{mehmet.tutar@eba.gov.tr} \\
	\And
	\href{https://orcid.org/0000-0001-7074-2876}{\includegraphics[scale=0.06]{orcid.pdf}\hspace{1mm}Serdar~Çiftçi} \\
	Department of Computer Engineering\\
	Harran University\\
	Şanlıurfa, Türkiye \\
	\texttt{serdarciftci@harran.edu.tr} \\
}

\renewcommand{\headeright}{}
\renewcommand{\undertitle}{}

\hypersetup{
pdftitle={Beyond Character Recognition: A Multi-Featured Handwriting Dataset for Demographic Attribute Analysis},
pdfauthor={Mehmet~Tutar, Serdar~Çiftçi},
pdfkeywords={Handwriting–Demographic Relations,
Multi-featured Handwritten Dataset,
Handwritten Character Recognition, 
Handwriting–Gender Relations,
Handwriting–Education Relations.},
}

\begin{document}
\maketitle

\begin{abstract}
Demographic inference from handwriting is a challenging and relatively underexplored research direction that extends beyond conventional character recognition. Most existing handwriting datasets are primarily designed for optical character recognition and provide limited demographic information, restricting their utility for studying writer-specific attributes. To address this gap, we introduce the Multi-Featured Handwritten Dataset (MFHD), a large-scale handwriting resource designed to support both character recognition and demographic attribute inference. Its core subset, MFHD-D, contains 200,000 handwritten digit samples collected from 20,000 individuals and is balanced across gender and education levels, enabling the novel task of inferring writer demographics from individual handwritten digits. We further introduce MFHD-TR, the first large-scale publicly available Turkish handwriting dataset, comprising 1,160,000 samples of lowercase and uppercase Turkish characters. Extensive experiments with state-of-the-art convolutional neural networks and Vision Transformer architectures demonstrate the effectiveness of MFHD for handwriting recognition, with MFHD-D achieving up to 98.97\% recognition accuracy. Beyond recognition performance, our findings demonstrate that even isolated handwritten digits contain discriminative demographic cues, establishing MFHD as a benchmark for investigating handwriting-based demographic attribute inference. By jointly supporting character recognition and demographic analysis at scale, MFHD provides a foundation for future research in biometrics, forensics, education, and social computing. The MFHD dataset is publicly available at \url{https://github.com/mtutar/MFHD}.
\end{abstract}


\section{Introduction}

Handwriting recognition has been a subject of study in the field of machine learning for a very long time.  In 1995, the US National Institute of Standards and Technology (NIST) published ``Special Database 19,'' which consists of binary images of characters (letters and digits) extracted from handwritten forms, featuring 62 labeled classes \citep{grother1995nist}. The preprocessed and formatted MNIST (Modified-NIST) dataset, which contains only digits and comprises 60,000 training samples and 10,000 test samples, was released in 1998 and has since served as a benchmark dataset for handwritten digit recognition tasks \citep{lecun1998gradient}. 
In 2016, NIST published a second version of its dataset, which includes binary images of 3,699 full-page handwritten forms, covering a total of 814,255 digits and letters in the same 62 classes \citep{grother2016nist}. This dataset has since become the primary reference for character recognition studies. Furthermore, in 2017, the Extended MNIST (EMNIST) dataset was introduced, offering a comprehensive collection of uppercase letters, lowercase letters, and digits, all organized in a format consistent with that of MNIST \citep{cohen2017emnist}. The C-Cube (Cursive Character Challenge) handwritten character dataset, released in 2006, represents a significant advancement in the field of character recognition, as it is structurally distinct from previously published datasets \citep{camastra2006offline}. This dataset comprises 57,293 characters in bitmap format, featuring both 26 lowercase and 26 uppercase forms of the Latin alphabet. Its unique structure and comprehensive range make it a valuable resource for researchers and practitioners in handwriting recognition and related areas.

Research has demonstrated that personal characteristics, particularly gender, can significantly influence an individual's writing style \citep{beech2005differences}. In light of this information, we developed a novel handwriting dataset, termed the Multi-featured Handwritten Dataset (MFHD), which includes participants' gender and education level. We conducted experiments to identify these features using only a single character.

To address these challenges, we propose the MFHD (Multi-Feature Handwritten Digit) dataset, which not only offers a larger and more diverse collection of samples but also incorporates additional demographic information, such as the gender and education level of the individuals who wrote each character. Furthermore, we introduce a collection of Turkish alphabet characters that include notched letters, such as `ç', `ğ', `ı', `ö', `ş', and `ü'. Currently, there are few Turkish handwriting datasets available, resulting in insufficient research on Turkish handwriting recognition. 
The MFHD dataset consists of two components: one is the universal Latin digits dataset (MHHD-D), and the other focuses on Turkish characters (MHFD-TR), encompassing both lower-case and upper-case letters of the Turkish alphabet. This supplementary data opens new avenues for research across various disciplines, including computer science, social science, and forensics. Importantly, this is the first publicly available large-scale dataset featuring handwritten characters from the Turkish alphabet. With its comprehensive attributes, the proposed MFHD dataset significantly fills a critical gap in the existing literature.

The main contributions of this study are summarized below.
\begin{itemize}
\itemsep=1pt 		
\itemindent=-2pt 	
\item \textbf{Introduction of a New Latin Digit Dataset:} We present MFHD-D, a large-scale handwritten digit dataset comprising 200,000 digit samples collected from 20,000 participants. It provides a more diverse and demographically balanced benchmark compared to existing datasets such as MNIST, DIDA, and USPS.

\item \textbf{Extension with the First Public Turkish Handwriting Dataset:} In addition to digits, we include MFHD-TR, a supplementary dataset containing 1,160,000 handwritten characters from the Turkish alphabet (both lowercase and uppercase). To the best of our knowledge, MFHD-TR is the first publicly available large-scale Turkish handwriting dataset, enabling research in Turkish character recognition and language- specific handwriting analysis.

\item \textbf{Inclusion of Demographic Annotations:} Each handwritten sample in MFHD is labeled with the writer’s gender and educational level, allowing large-scale demographic analysis from handwriting—an unprecedented feature at this scale.

\item \textbf{Benchmarking with CNN and Transformer Models:} We conduct comprehensive experiments comparing MFHD-D against established digit datasets using CNN and Transformer-based models, showing that MFHD-D achieves superior accuracy and consistency.

\item \textbf{Demographic Prediction from a Single Character:} We demonstrate that gender and education level can be inferred from a single handwritten character with accuracies of up to 65.90\% (random baseline: 50\%) and 54.65\% (random baseline: 25\%), respectively. This finding opens new avenues for research in biometrics, forensics, and the social sciences.

\end{itemize}

\section{Related Work}
\label{sec:headings}

Numerous handwriting datasets have been developed in various languages and alphabets. For instance, datasets exist for Arabic \citep{el2007two, mahmoud2012khatt, el2007ifn}, Chinese \citep{liu2011casia}, Indian \citep{manjusha2019developing, inunganbi2021meitei}, Korean \citep{kim1996handwritten}, French \citep{arvanitopoulos2017handwritten, grosicki12008rimes, viard1999ireste}, Spanish \citep{toselli2004integrated, espana2004spartacus}, Swedish \citep{kusetogullari2020ardis, cheddad2021shibr, yavariabdi2022cardis}, Kazakh \citep{toiganbayeva2022kohtd}, Russian \citep{nurseitov2021handwritten}, and Latin \citep{grother1995nist, marti2002iam, hull1994database}. In addition, several multilingual datasets have been created, including Arabic-English \citep{al2012quwi}, English-German \citep{kleber2013cvl}, and Turkish-Hungarian-English \citep{bartos2020multilingual}. There are also datasets featuring characters extracted from historical documents, with examples including English \citep{rath2007word, wuthrich2009language}, Spanish \citep{serrano2010rodrigo}, Greek \citep{gatos2015grpoly}, Swedish \citep{kusetogullari2021digitnet}, and Latin \citep{fischer2011transcription}.

The research landscape on Turkish handwriting recognition is relatively sparse. Several studies have been conducted using proprietary datasets that are not publicly accessible \citep{csekerci2007birlecsik,csekerci2006sozluk}. In 2003, Çapar et al. \citep{ccapar2003turkish} introduced the first Turkish handwriting dataset, which comprised 20,000 capital letters. A more extensive investigation into Turkish handwriting recognition was undertaken in 2020, resulting in the development of the T-H-E Dataset \citep{bartos2020multilingual}. This dataset is publicly available and encompasses 78 distinct classes of handwriting from Turkish, Hungarian, and English, collected from 200 participants, totaling 156,000 lowercase and uppercase letters.

The literature review has underscored the challenges posed by unbalanced and inconsistent handwritten datasets, which result in performance variability of algorithms across different data collections. Additionally, the limited availability of publicly accessible Turkish handwriting datasets presents a significant barrier to research in Turkish handwriting character recognition. To tackle these issues, we have developed the proposed MFHD dataset. This dataset not only offers a solution for achieving a balanced and consistent handwriting corpus but also incorporates Turkish handwriting characters, along with supplementary information regarding gender and education level. Such features will facilitate a broader scope of research studies in this area. 

In this study, we introduce the MFHD dataset, a large-scale handwriting corpus collected to enable not only character recognition but also demographic inference tasks by incorporating detailed annotations on gender and educational level. The inclusion of these attributes addresses a critical gap in existing handwriting datasets and supports a wide range of real-world applications. In historical and archival research, these inferences can aid in classifying unsigned documents and enriching metadata in large-scale digitization projects, thus providing deeper sociocultural insights. In the educational domain, demographic prediction from handwriting can enhance adaptive learning platforms by personalizing instructional content to match the learner’s inferred academic level, and can also support more nuanced analysis of educational surveys while maintaining anonymity. Handwriting-based predictions of gender and educational level can support research in sociolinguistics and psychometrics. Cognitive and psycholinguistic studies can leverage MFHD to investigate how writing behavior varies across demographic groups, offering new perspectives on cultural, linguistic, and psychological patterns. Furthermore, integrating demographic inferences into biometric systems \citep{11096608}, alongside handwritten signature authentication, can improve authentication by adding a secondary layer of verification. In handwriting-aware user interfaces such as digital forms, smart devices, and wearable devices \citep{8698222}, real-time demographic predictions can guide dynamic adjustments to layout and content, enhancing usability and engagement. Beyond these, marketing, recruitment, and human–computer interaction systems may benefit from ethically grounded demographic personalization without requiring explicit disclosure. Overall, MFHD lays the groundwork for interdisciplinary research that bridges handwriting analysis, demographic modeling, and practical deployment in intelligent systems. A summary of the characteristics of commonly used handwriting recognition datasets can be found in Table \ref{table:litdata}.

\begin{table}[h!t] 

\caption{Summary and characteristics of some handwriting recognition datasets from the literature. Abbreviations used: (c) and (w) stand for characters and words, respectively.}
\begin{adjustbox}{width=1.0\columnwidth,center}
\begin{tabular}{lccccccc}
\hline
Datasets & Lowercase & Uppercase & Digits & Number of subjects & Total characters/words & Gender & Education \\
\hline
1 Capar et al.\cite{ccapar2003turkish} & \xmark & \cmark & \cmark & \xmark & 27,000 (c) & \xmark & \xmark \\
2 Sekerci and Kandemir \cite{csekerci2006sozluk} & \cmark & \cmark & \xmark & 172 & 9,976 (c) & \xmark & \xmark \\
3 NIST SD 19  \cite{grother2017nist} & \cmark & \cmark & \cmark & 3,600 & 814,255 (c) & \xmark & \xmark \\
4 MNIST \cite{lecun1998gradient} & \xmark & \xmark & \cmark & 500 & 70,000 (c) & \xmark & \xmark \\
5 EMNIST \cite{cohen2017emnist} & \cmark & \cmark & \cmark & 3,600 & 814,255 (c) & \xmark & \xmark \\
6 C-Cube Dataset \cite{camastra2006offline} & \cmark & \cmark & \xmark & \xmark & 57,293 (c) & \xmark & \xmark \\
7 Hasyv2 Dataset \cite{thoma2017hasyv2} & \cmark & \cmark & \cmark & 477 & 168,233 (c) & \xmark & \xmark \\
8 T-H-E Dataset \cite{bartos2020multilingual} & \cmark & \cmark & \xmark & 200 & 156,000 (c) & \xmark & \xmark \\
9 M Şekerci \cite{csekerci2007birlecsik} & \cmark & \cmark & \cmark & 172 & 11,696 (c) & \xmark & \xmark \\
10 CASIA \cite{liu2011casia} &  & unspecified &  & 1,020 & 1,350,000 (c) & \xmark & \xmark \\
11 PE92 Korean Database \cite{kim1996handwritten} &  & unspecified &  & 500 & 235,000 (c) & \xmark & \xmark \\
12 AHDBase Dataset \cite{el2007two} & \xmark & \xmark & \cmark & 700 & 70,000 (c) & \xmark & \xmark \\
13 KHATT Dataset \cite{mahmoud2012khatt} &  & word &  & 1,000 & 178,255 (w) & \cmark $^*$ & \cmark $^*$ \\
14 IAM Dataset \cite{marti2002iam} &  & word &  & 400 & 82,227 (w) & \xmark & \xmark \\
15 Malamayam Dataset\cite{manjusha2019developing} &  & unspecified &  & 77 & 29,302 (c) & \cmark $^*$ & \xmark \\
16 Toselli et al. \cite{toselli2004integrated} &  & word &  & 29 & 2,127 (w) & \xmark & \xmark \\
17 The SPARTACUS-Database \cite{espana2004spartacus} &  & word &  & 1,500 & 100,000 (w) & \xmark & \xmark \\
18 CFRAMUZ Dataset \cite{arvanitopoulos2017handwritten} &  & word &  & 1 & 18,000 (w) & \xmark & \xmark \\
19 HKR Database \cite{nurseitov2021handwritten} &  & unspecified &  & 200 & 715,699 (c) & \xmark & \xmark \\
20 USPS Database \cite{hull1994database} & \xmark & \xmark & \cmark & \xmark & 9,298 (c) & \xmark & \xmark \\
21 ARDIS Dataset IV \cite{kusetogullari2020ardis} & \xmark & \xmark & \cmark & \xmark &  7,600 (c) & \xmark & \xmark \\
22 SHIBR Dataset \cite{cheddad2021shibr} &  & word &  & \xmark &  15,000 (w) & \xmark & \xmark \\
23 CArDIS Dataset \cite{yavariabdi2022cardis} & \cmark & \xmark & \xmark & \xmark & 116,000 (c) & \xmark & \xmark \\
24 DIDA Database \cite{kusetogullari2021digitnet} & \xmark & \xmark & \cmark & \xmark & 252,860 (c) & \xmark & \xmark \\
25 IRONOFF Database  \cite{viard1999ireste} &  & word &  & 700 & 50,000 (w) & \xmark & \xmark \\
26  Rimes Database \cite{grosicki12008rimes} &  & word &  & 1,300 & 300,000 (w) & \xmark & \xmark \\
27 Saint Gall Database \cite{fischer2011transcription} &  & word &  & 1 & 11,597  (w) & \xmark & \xmark \\
28 IFN/ENIT-database \cite{el2007ifn} &  & word &  & 411 & 26,459   (w) & \xmark & \xmark \\
29 QUWI Dataset \cite{al2012quwi} &  & word &  & 1,017 & 160,000 (w) & \xmark & \xmark \\
30 CVL-DataBase  \cite{kleber2013cvl} &  & word &  & 311 & 101,069 (w) & \xmark & \xmark \\
31 Washington Database  \cite{rath2007word} &  & word &  & 2 & 4,894  (w) & \xmark & \xmark \\
32 The Parzival Database \cite{wuthrich2009language} &  & word &  & 3 & 23,478 (w) & \xmark & \xmark \\
33 RODRIGO Database \cite{serrano2010rodrigo} &  & word &  & \xmark & 232,000 (w) & \xmark & \xmark \\
34 GRPOLY-DB  \cite{gatos2015grpoly} &  & word &  & \xmark & 4,939  (w) & \xmark & \xmark \\
35 Mayek27 Dataset  \cite{inunganbi2021meitei} &  & unspecified &  &  90 &  4,900  (c) & \xmark & \xmark \\
36 KOHTD Dataset  \cite{toiganbayeva2022kohtd} &  & word &  & 643 & 140,335  (w) & \xmark & \xmark \\
37 \textbf{MFHD (Ours)} & \cmark & \cmark & \cmark & \textbf{20,000} & \textbf{1,360,000} (c) & \cmark & \cmark \\
\hline
\multicolumn{6}{@{}l}{$^*$ In these studies, information such as gender and education was collected from participants but not included in the dataset.}
\end{tabular}
\label{table:litdata}
\end{adjustbox}
\end{table}

\section{Research Objectives}
The purpose of this study can be explained through three primary research questions. Firstly, \textit{``Can we determine an individual's gender and education level by analyzing just a single character of their handwriting?''} To explore this query, we developed a new multi-feature handwriting dataset tailored specifically for our research. Secondly, \textit{``Does the accuracy of handwriting recognition improve as the size of the dataset expands?''} To investigate this, we collected handwriting samples from 20,000 participants, allowing for a comprehensive analysis of the dataset's impact on recognition accuracy. 
Finally, \textit{``Do state-of-the-art handwriting recognition algorithms perform consistently across various datasets?''} We assessed these algorithms using benchmark datasets alongside our unique multi-feature handwriting dataset. 
Importantly, in creating our multi-feature handwriting dataset, we not only addressed our research questions but also compiled the largest collection of Turkish handwritten characters to date. This resource will serve as a valuable tool for future studies focused on handwritten Latin-digit character recognition and Turkish handwritten character recognition.

\section{MFHD (Multi-Featured Handwritten Dataset) }

The handwriting samples were collected from 20,000 individual participants, with detailed information regarding their gender and education level. The MFHD handwritten dataset is comprised of two principal components: MFHD-D and MFHD-TR. The MFHD-D dataset includes digits ranging from 0 to 9, which are categorized into ten distinct classes. In addition, the MFHD-TR dataset encompasses Turkish letters divided into two subgroups: MFHD-TRU for uppercase letters and MFHD-TRL for lowercase letters, each containing twenty-nine classes. 

Collectively, the MFHD dataset consists of a total of 1,360,000 images. The letters and digits represented in the Turkish alphabet, which utilizes Latin characters, are illustrated in Fig. \ref{FIG:TTT}.

\subsection{MFHD Turkish Text Template Preparation Process}

The handwriting data for this study was meticulously collected using a specially designed A4-sized form, known as the Turkish Text Template (TTT). According to the regulations established by the Personal Data Protection Board (KVKK)~\footnote{Personal Data Protection Authority (Kişisel Verileri Koruma Kanunu/KVKK), Access: 16.12.2019}, the TTT forms were collected voluntarily and do not include any personal information. Participants were free to use any type of pen while being instructed to remain within the designated character areas outlined on the TTT form.

\begin{figure*}[h!]
	\centering	\fbox{\includegraphics[width=0.50\textwidth,height=4.2in]{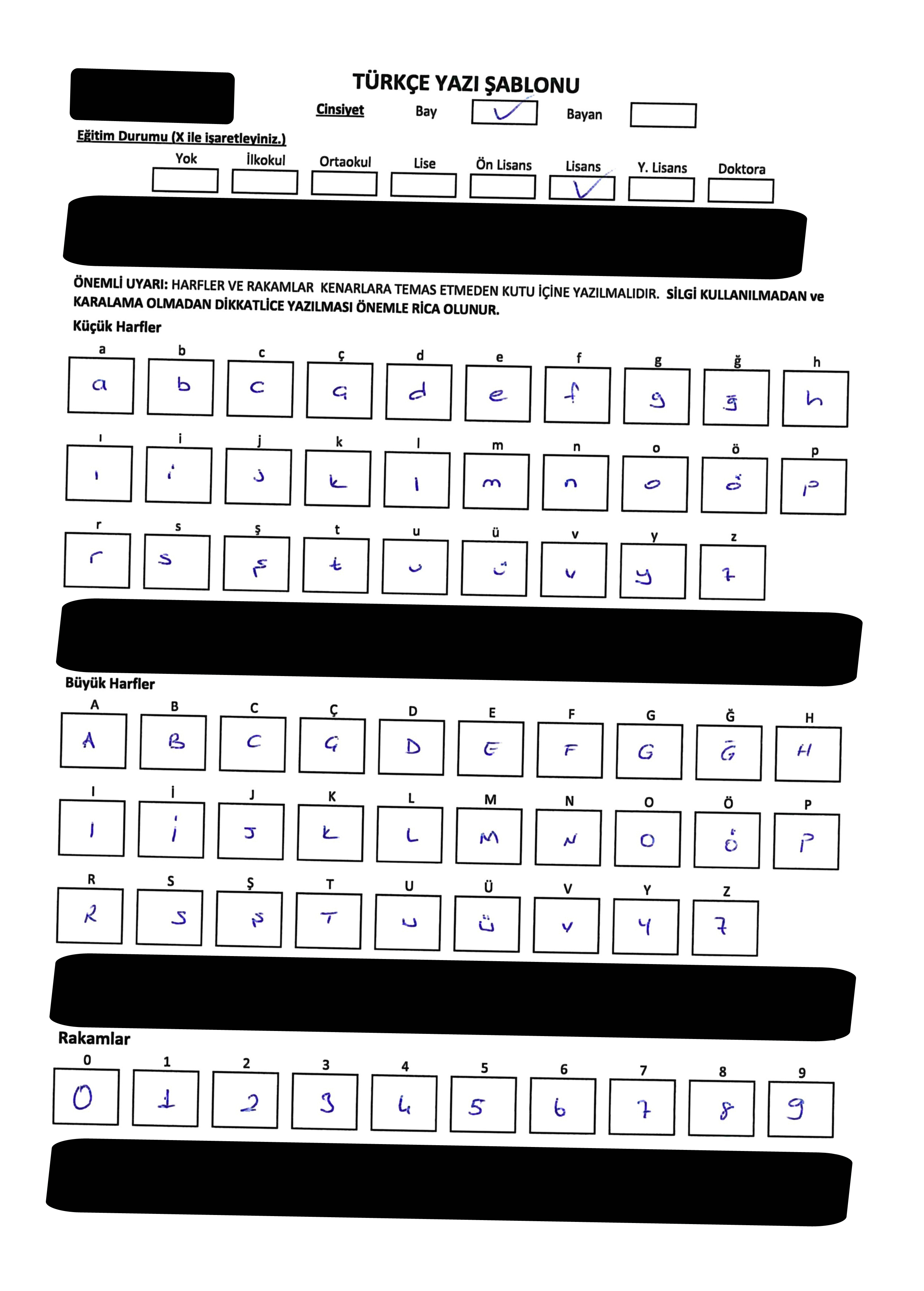}}
	\caption{A randomly selected unaligned filled TTT form. The fields that are marked with black regions are not included in this study since they proved to be irrelevant to the study.}
	\label{FIG:TTT}
\end{figure*}

The TTT form comprises four distinct sections: Features, lowercase letters, uppercase letters, and digits. The Features section collects demographic information, including gender and education level. The Lowercase and Uppercase sections each consist of 29 character fields, while the digit section contains ten fields for the numbers 0 through 9, bringing the total number of fields in the TTT form to 78.

It is essential to note that the fields marked with black areas on the TTT form were excluded from this study, as they were considered irrelevant to the research objectives. An example of a randomly selected non-aligned TTT form is presented in Fig. \ref{FIG:TTT}, maintaining the original aspect ratio.

\subsection{MFHD TTT Data Collection Process}

Handwriting samples were obtained from participants who gave their consent after being informed about the data collection process, as approved by an ethical committee decision~\footnote{Permission for data collection was approved by the Ethics Committee of Harran University (affiliation withheld for blind review), Institute of Social and Human Sciences, under document date/number: 08/01/2020–E.1343.}. Participants of diverse genders and educational backgrounds completed TTT forms in various settings, including schools, universities, and public locations.

The data collection process spanned approximately 24 months. It took place in 14 cities, covering 18 universities and a variety of educational settings, including elementary, middle and high schools, as well as public and private institutions and other public areas. We trained volunteer teachers and graduate students to ensure accurate data collection. The process was carried out with the supervision of the authors and volunteers. On average, the participants spent about 7 minutes completing the TTT forms.

For the MFHD dataset, we collected TTT forms from a total of 29,500 distinct participants. After manual review, incomplete forms were discarded, resulting in 25,150 valid submissions. These forms were subsequently scanned at 300 dpi resolution in color mode and stored as digital images. However, during the scanning process, certain digitized forms produced noise or exhibited irregular shapes, resulting in a reduction of the dataset to 21,300 forms. To ensure a balanced representation of gender and educational levels, we ultimately selected 20,000 forms for the final dataset.

\subsection{MFHD Dataset Structure }
In the final version of the MFHD dataset, we processed, labeled and organized the selected 20,000 TTT forms to create an easily usable format. The steps taken were as follows:

\begin{enumerate}
\itemsep=-2pt 		
\itemindent=12pt 	
\item Feature storage  
\item Form alignment  
\item Noise removal  
\item Character detection, extraction, and grayscale conversion  
\item Color inversion and size normalization of characters  
\item Character labeling  
\end{enumerate}

\subsubsection{Feature Storage }
\label{subsubsection}
In this step, we extracted the feature information from the digitized dataset of 20,000 forms. Using our custom software, we successfully identified and extracted the features of gender and educational level from each form. This extraction process was subsequently validated by manual checks to ensure the accuracy of the features. The organized data was then stored in a CSV file named MFHD-Feature, which contains 20,001 rows in three columns. The first row includes the feature names, while the subsequent rows provide the data corresponding to each form. The first column represents the form numbers, and the remaining columns represent the gender and educational level, respectively. A representation of the contents of the MFHD-Feature file is illustrated in Fig. \ref{FIG:FeFile}.

\begin{figure}[h!]
	\centering
    \begin{verbatim}
        MFHD-Feature.csv 
            Form-id,Gender,Education 
            1,Male,Elementary-School
            2,Male,Elementary-School
            .
            20000,Female,Postsecondary
    \end{verbatim}
    \caption{Contents of the MFHD-Feature file. }
    \label{FIG:FeFile}
\end{figure}

The information in the MFHD-Feature file is organized as Form-id, Gender, Education, and is explained as follows:

\textit{Form-id:}  It refers to the unique identification number of each participant who completed the form, ranging from 1 to 20,000.

\textit{Gender:} This field specifies the participant's gender. The MFHD dataset is balanced, comprising 10,000 male and 10,000 female participants.

\begin{figure}[h!]
	\includegraphics[width=4in]{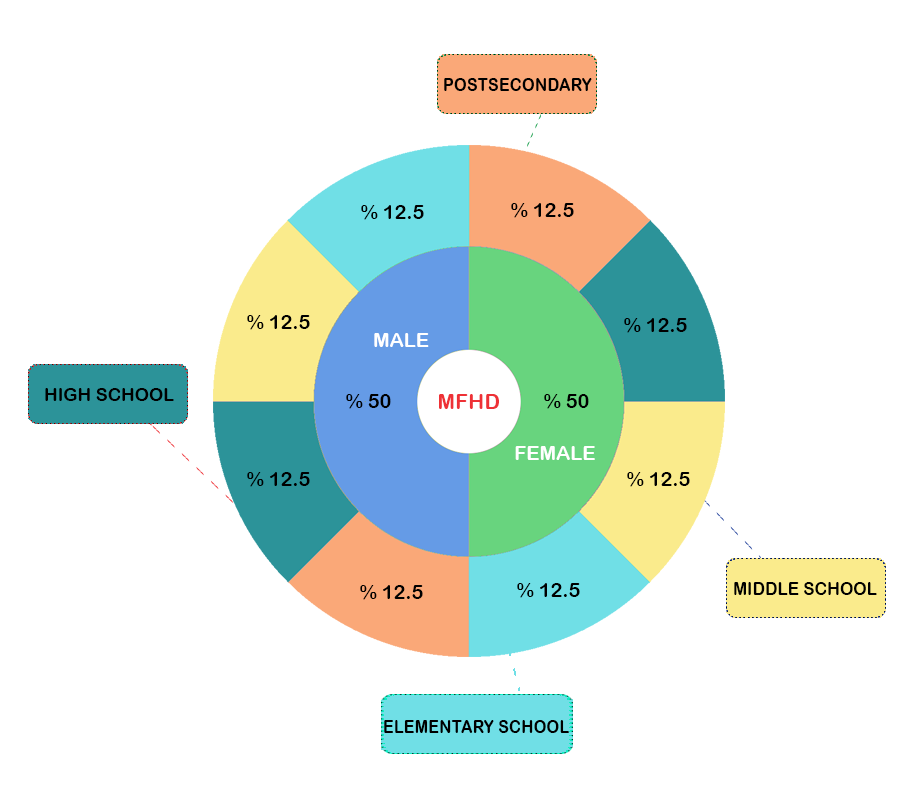}
\centering
\caption{The distribution of the MFHD dataset by gender and education level.}
\label{FIG:MFHD}
\end{figure}

\textit{Education:} It indicates the educational level of the participant, classified as elementary, middle school, high school, and postsecondary. The postsecondary category includes undergraduate, graduate, and doctoral degrees ~\footnote{https://nces.ed.gov/programs/digest/d01/fig1.asp (Access: 17.02.2022)}. The MFHD dataset contains an equal distribution across educational levels, with 5,000 participants in each category. The general distribution of the MFHD dataset by gender and educational level is illustrated in Fig. \ref{FIG:MFHD}.

\subsubsection{Form Alignment}
\label{subsubsection}
\begin{figure*}
\centering
\fbox{\subfloat{\includegraphics[width=2.7in]{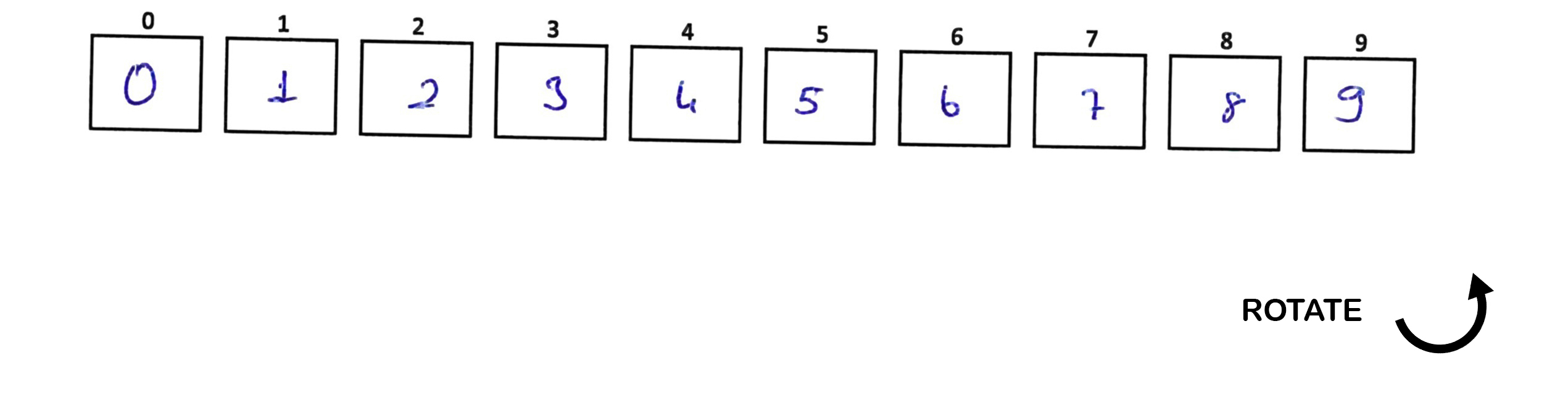}}%
}
\hfil
\fbox{\subfloat{\includegraphics[width=2.7in]{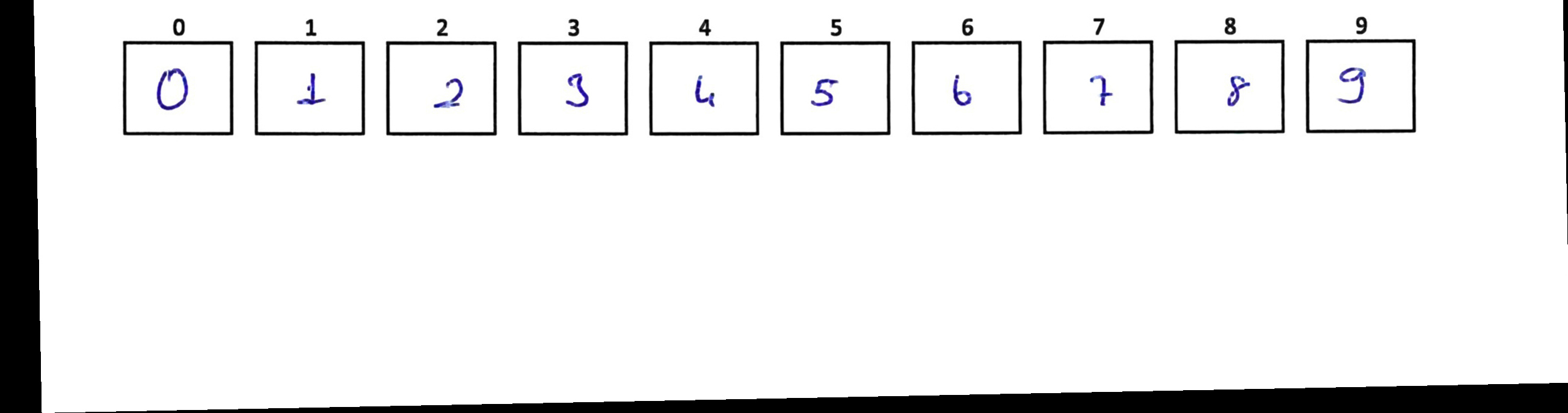}}%
}
\caption{Alignment result of the sample form: a) axis-shifted section, b) aligned section.}
\label{FIG:HiForm}
\end{figure*}

During the digitization process, some TTT forms exhibited both visible and non-visible axis shifts in both horizontal and vertical directions. To address this, we aligned the TTT forms prior to extracting characters from their respective fields. The alignment process involved comparing all axes of the forms against the original TTT axis. As illustrated in  Fig. \ref{FIG:HiForm}, the aligned section of an axially shifted form is depicted, with the black stripes in the figure indicating the direction and magnitude of the alignment.

\subsubsection{Noise Removal}
\label{subsubsection}
\begin{figure}[h!]
\centering
\fbox{\subfloat{\includegraphics[width=0.25\textwidth,height=0.97in]{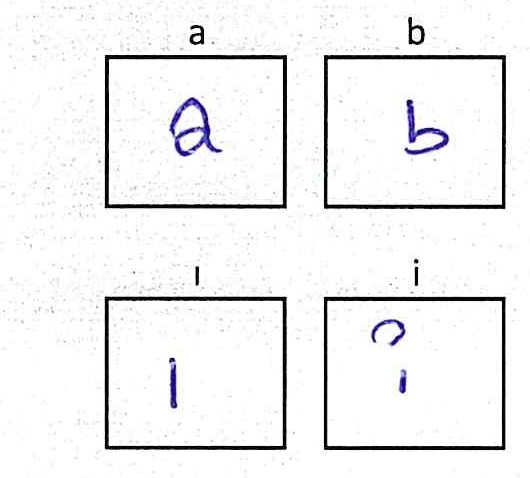}}
\label{fig_first_case}}
\hfil
\fbox{\subfloat{\includegraphics[width=0.25\textwidth,height=0.97in]{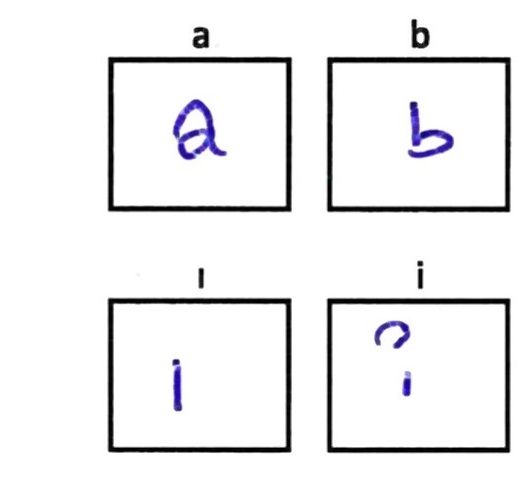}}
\label{fig_second_case}}			 
\caption{Result of noise removal: a) a section from a noisy form, b) the section from the respected noise-reduced form.}
\label{FIG:GurFor}
\end{figure}

Digitized forms may contain noise introduced by the scanner or dust particles present between pages. To mitigate this issue, we used a median filter with a 3x3 kernel for noise reduction. Fig. \ref{FIG:GurFor} illustrates a section of the form after the application of the filter, showcasing the improved clarity.

\subsubsection{Character Detection, Extraction, and Grayscale Conversion}
\label{subsubsection}
\begin{figure}[h!]
	\centering
	\includegraphics[scale=0.2]{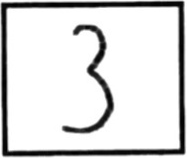}
	\includegraphics[scale=0.2]{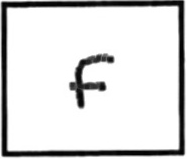}
	\includegraphics[scale=0.2]{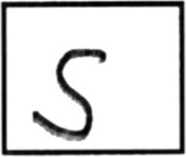}
	\includegraphics[scale=0.2]{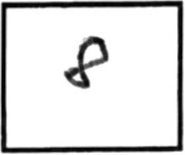}
	\includegraphics[scale=0.2]{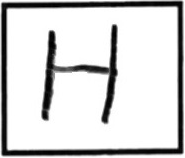}
	\includegraphics[scale=0.2]{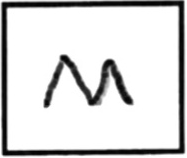}
	\caption{Example of extracted characters.}
	\label{FIG:ForKar}
\end{figure}

After aligning the forms and eliminating noise, we utilized morphological operations to extract the characters. Each character was assigned a unique code number that corresponds to its position in both the horizontal and vertical axes. In total, we identified 68 character fields that comprise 29 lowercase letters, 29 uppercase letters, and 10 digits. Before saving, the extracted characters were converted from RGB to grayscale. An example of the extracted characters is illustrated in  Fig. \ref{FIG:ForKar}.

\subsubsection{Color Inversion and Size Normalization of Characters}
\label{subsubsection}
The colors of the characters were inverted after the black borders surrounding them were removed (\textit{cf.} Fig. {\ref{FIG:ForKar}). The inverted characters were centered within the designated region, and their pixel depth was subsequently reduced to 8 bits by thresholding. These images were then saved in PNG format with dimensions of 128x128 pixels. Several examples of inverted characters are shown in  Fig. \ref{FIG:TersKar}.

\begin{figure}[ht]
	\centering
	\includegraphics[scale=0.26]{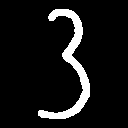}
	\includegraphics[scale=0.26]{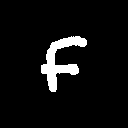}
	\includegraphics[scale=0.26]{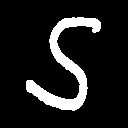}
	\includegraphics[scale=0.26]{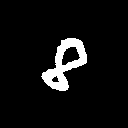}
	\includegraphics[scale=0.26]{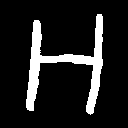}
	\includegraphics[scale=0.26]{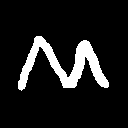}
	\centering
	\caption{Example of characters whose colors are inverted (in size 128x128 pixels).}
	\label{FIG:TersKar}
\end{figure}

The vector contours of the white characters were computed against a black background (\textit{cf.} Fig. \ref{FIG:TersKar}) and subsequently normalized to a size of 20x20 pixels while preserving the original aspect ratios \cite{lecun1998gradient}. The output from the normalization algorithm consists of grayscale values, with the centers of the characters, now standardized to 20x20 pixels, positioned at the center of a 28x28 pixel area. Consequently, the images within the MFHD dataset exhibit the same characteristics in terms of image size and grayscale values as those of the MNIST benchmark dataset. Examples of these normalized characters can be found in Fig. \ref{FIG:KarNor}.

\begin{figure}[ht]
	\centering
	\includegraphics[scale=1.2]{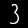}
	\includegraphics[scale=1.2]{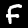}
	\includegraphics[scale=1.2]{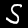}
	\includegraphics[scale=1.2]{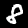}
	\includegraphics[scale=1.2]{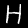}
	\includegraphics[scale=1.2]{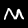}
	\caption {Example of normalized characters (in size 28x28 pixels).}
	\label{FIG:KarNor}
\end{figure}

While several rotations and alignments were applied to certain datasets noted in Table \ref{table:litdata}, we chose not to implement these operations on the characters extracted from the TTT forms. Such transformations could potentially distort the participants' handwriting, which is crucial for accurate information extraction.

\subsubsection{Character Labeling }
\label{subsubsection}

The MFHD dataset is composed of two distinct parts: MFHD-D and MFHD-TR. The MFHD-D dataset includes digits organized into 10 classes, while the MFHD-TR dataset encompasses lowercase letters (designated as MFHD-TRL) and uppercase letters (designated as MFHD-TRU), with each set containing 29 classes based on the Turkish alphabet, which utilizes Latin letters. In addition, feature information files accompany each dataset (\textit{cf.} Fig. \ref{FIG:FeFile}).

\begin{itemize} 
\itemsep=-1pt 		
\itemindent=-3pt 	

\item \textbf{MFHD-D} (MFHD-Digits): It contains digits from the MFHD dataset and ranges from 0 to 9.
Example character labels for three classes can be seen in  Fig. \ref{FIG:KarET}.

\item \textbf{MFHD-TRL} (MFHD-TR-Lower Case): It contains lowercase letters from the MFHD dataset and ranges from 'a' to 'z' in the Turkish alphabet. Each letter has a matching number between 1 and 29, i.e., 'a' is marked as '1' and 'z' as '29'.

\item \textbf{MFHD-TRU} (MFHD-TR-Upper Case): It contains lowercase letters from the MFHD dataset and ranges from 'A' to 'Z' in the Turkish alphabet. Similarly, each letter has a matching number between 1 and 29, i.e., 'A' is marked as '1' and 'Z' as '29'.

\end{itemize}

\begin{figure}[ht]
\centering

\subfloat{\includegraphics[width=.08\columnwidth]{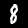}}
\hfil
\subfloat{\includegraphics[width=.08\columnwidth]{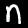}		}
\hfil
\subfloat{\includegraphics[width=.08\columnwidth]{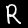}	}			
\caption{ Example of character labels. The label was formed as a class name and form ID (participant number). For instance, a) the digit 8 with the form ID: 571, b) 17 for the letter 'n,' form ID: 1071, and c) 21 for the letter 'R,' form ID: 1453.}
\label{FIG:KarET}
\end{figure}

\section{Experiments}
The experiments performed consist of three main parts. First, we compare the recognition performance of the MFHD-D handwritten digit dataset with that of widely used benchmark datasets, including MNIST, DIDA, and USPS. This comparison aims to evaluate the robustness of the proposed dataset and the consistency of the recognition methods across different sources. Second, we apply state-of-the-art handwritten character recognition methods to the MFHD-TR handwriting dataset to assess its effectiveness for Turkish handwriting recognition. Finally, we extracted gender and education level characteristics from both the MFHD-D and MFHD-TR datasets to explore their potential for demographic analysis.

In the first part of the experiments, we applied widely used CNN-based and Transformer-based methods from the literature to the MFHD-D, MNIST, DIDA, and USPS datasets. For CNN-based models, we employed ResNet \citep{he2016deep}, EfficientNet \citep{tan2019efficientnet}, and InceptionNet \citep{szegedy2016rethinking}. For the Transformer-based models, we used ViT \citep{dosovitskiy2020image}, DeiT \citep{touvron2021training}, and BEiT \citep{bao2021beit}. In the second part, the same CNN and Transformer-based models were applied to the MFHD-TR dataset for the recognition of Turkish handwritten characters. In the third part, we applied these methods to both the MFHD-D and MFHD-TR datasets to perform handwriting recognition to predict the gender and education level of the participants. The datasets and methods used in these experiments are described in more detail in the following.

Experiments on the MFHD-D, MFHD-TRL, MFHD-TRU, MNIST, DIDA, and USPS datasets were conducted in the Google Colab Pro+ environment, which provides 12.7 GB of system RAM, 15.0 GB of GPU RAM, 235.7 GB of disk space, and an NVIDIA Tesla P100 GPU.

\subsection{Used Methods}
Recent advances in large language models (LLMs) have significantly transformed natural language processing; however, these models are not directly applicable to our task, which involves recognition from handwriting images rather than textual data. Consequently, we focused on CNN-based and visual transformer-based architectures specifically designed for image-based analysis.
The evaluated models include ResNet~\citep{he2016deep}, EfficientNet~\citep{tan2019efficientnet}, InceptionNet~\citep{szegedy2016rethinking}, ViT~\citep{dosovitskiy2020image}, DeiT~\citep{touvron2021training}, and BEiT~\citep{bao2021beit}.
For our experiments, we used the PyTorch Image Models (timm) library~\footnote{https://huggingface.co/timm}, training each model with a batch size of 128 for 20 epochs using the Adam optimizer with a learning rate of 1e-4.

\subsubsection{ResNet}
ResNet (Residual Networks) is a widely used deep convolutional neural network (CNN) architecture that leverages residual connections to facilitate faster convergence and address the vanishing gradient problem~\citep{he2016deep}. In this study, we used the 18-layer ResNet18 model.

\subsubsection{EfficientNet}
EfficientNet is a convolutional neural network (CNN) architecture that balances high accuracy with low computational cost by uniformly scaling network depth, width, and resolution~\citep{tan2019efficientnet}. It requires fewer parameters and less computation compared to traditional CNNs. In this study, we used the EfficientNet-B0 baseline model.

\subsubsection{InceptionNet}
InceptionNet is a convolutional neural network architecture that enhances both computational efficiency and accuracy by incorporating parallel convolutional filters of different sizes within a single layer~\citep{szegedy2016rethinking}. This multi-branch design allows the network to simultaneously capture features at various scales. In this study, we used the InceptionNet\_V3 model, which balances accuracy and efficiency for large image datasets.

\subsubsection{ViT}
Vision Transformers (ViT) \citep{dosovitskiy2020image} divide an image into $16 \times 16$ patches, which are then flattened and processed as tokens, similar to those in natural language processing. ViT models are known for their high efficiency and low resource consumption \citep{touvron2021training}. In this study, we used the ViT-Tiny Patch16-224 model.

\subsubsection{DeiT}
DeiT (Data-efficient Image Transformer) is a distillation-based model consisting of a teacher–student architecture, where the student learns from a pre-trained teacher model \citep{touvron2021training}. It is well suited for training on small datasets. In this study, we used the DeiT-Tiny Patch16-224 model.

\subsubsection{BEiT}
BEiT (BERT Pre-Training of Image Transformers) \citep{bao2021beit} is a vision transformer model inspired by the BERT architecture. It learns visual representations by randomly masking image patches and predicting the masked regions using pretrained visual tokens. In this study, we utilized the BEiT-Base Patch16-224 model.

\subsection{Digit Datasets Used In Our Experiments}
We used the DIDA, USPS, MNIST, and MFHD-D datasets in our experiments and compared their results. Detailed descriptions of each dataset are provided below, and the numbers of training, test, and total images are summarized in Table \ref{table:DATASETS}. Sample character images from the datasets are displayed in Fig. \ref{FIG:datasets}.

\begin{table}[ht!]
\caption{Dataset Sizes: Training, Test, and Total image counts for DIDA, USPS, MNIST, and MFHD-D.}
\centering
\tiny
\begin{adjustbox}{width=.55\columnwidth,center}
\begin{tabular}{lccc}
\hline
    Datasets & Train Images & Test Images & Total Images \\
\hline
    DIDA & 202,293 & 50,567 & 252,860 \\
\hline
    USPS & 7,291 & 2,007 & 9,298  \\
\hline
    MNIST & 60,000  & 10,000 & 70,000 \\
\hline
    \textbf{MFHD-D} & \textbf{160,000} & \textbf{40,000} & \textbf{200,000} \\
\hline
    \end{tabular}%
  \label{table:DATASETS}
  \end{adjustbox}
\end{table}%

\subsubsection{DIDA Database}
The historical handwritten digits database DIDA was created by cropping digits from 75,000 distinct document images \citep{kusetogullari2021digitnet}. It includes digits in a wide range of fonts, sizes, and orientations totaling 252,860 handwritten digit samples in 10 classes (0-9). The images are not normalized in size, nor are they denoised or pre-processed. Therefore, to ensure comparability with the MNIST and MFHD datasets, we normalized the DIDA images to a resolution of 28×28 pixels for our experiments. The dataset was split into training and test sets, comprising 80\% (202,293 images) and 20\% (50,567 images), respectively.

\subsubsection{USPS Database}
The USPS database contains cropped grayscale images of handwritten postal digits, each sized 16×16 pixels \citep{hull1994database}. For consistency with the MNIST and MFHD-D datasets, we normalized these images to 28×28 pixels. The dataset comprises a total of 9,298 images, with 7,291 used for training and 2,007 for testing.

\subsubsection{MNIST Dataset}
The Modified NIST (MNIST) dataset \citep{lecun1998gradient} is derived from a subset of the original NIST dataset \citep{grother1995nist}, consisting of 60,000 training images (from the SD-3 subset) and 10,000 test images (5,000 from SD-1 and 5,000 from SD-3). The original binary images are normalized to fit within a 20×20 pixel bounding box while preserving their aspect ratio. Due to the use of anti-aliasing (image interpolation), the resulting images contain grayscale values \citep{lecun1998gradient}. Each image is then centered within a 28×28 pixel field based on the calculated center of mass. The MNIST dataset has become a standard benchmark for handwritten digit recognition. In our experiments, we used the MNIST images in their original size ($28 \times 28$).

\begin{figure*}[h!t]
	\centering
	\includegraphics[scale=0.9]{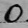}
	\includegraphics[scale=0.9]{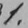}
	\includegraphics[scale=0.9]{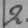}
	\includegraphics[scale=0.9]{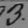}
	\includegraphics[scale=0.9]{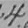}
	\includegraphics[scale=0.9]{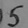}
	\includegraphics[scale=0.9]{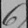}
	\includegraphics[scale=0.9]{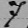}
	\includegraphics[scale=0.9]{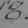}
	\includegraphics[scale=0.9]{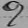}
	\centering

	\centering
	\includegraphics[scale=0.9]{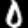}
	\includegraphics[scale=0.9]{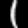}
	\includegraphics[scale=0.9]{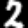}
	\includegraphics[scale=0.9]{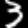}
	\includegraphics[scale=0.9]{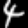}
	\includegraphics[scale=0.9]{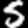}
	\includegraphics[scale=0.9]{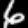}
	\includegraphics[scale=0.9]{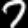}
	\includegraphics[scale=0.9]{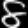}
	\includegraphics[scale=0.9]{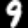}
	\centering
    
	\centering
	\includegraphics[scale=0.9]{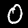}
	\includegraphics[scale=0.9]{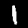}
	\includegraphics[scale=0.9]{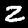}
	\includegraphics[scale=0.9]{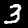}
	\includegraphics[scale=0.9]{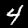}
	\includegraphics[scale=0.9]{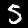}
	\includegraphics[scale=0.9]{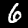}
	\includegraphics[scale=0.9]{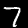}
	\includegraphics[scale=0.9]{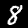}
	\includegraphics[scale=0.9]{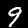}
	\centering
    
	\centering
	\includegraphics[scale=0.9]{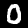}
	\includegraphics[scale=0.9]{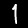}
	\includegraphics[scale=0.9]{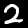}
	\includegraphics[scale=0.9]{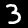}
	\includegraphics[scale=0.9]{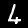}
	\includegraphics[scale=0.9]{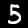}
	\includegraphics[scale=0.9]{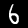}
	\includegraphics[scale=0.9]{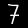}
	\includegraphics[scale=0.9]{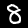}
	\includegraphics[scale=0.9]{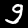}
	\centering
	\caption{Example character images from the DIDA, USPS, MNIST, and MFHD-D datasets, shown from top to bottom (28×28 pixels each).}
	\label{FIG:datasets}
\end{figure*}

\subsection{Experiments on Handwritten Digits (MFHD-D)}
To evaluate the performance of handwritten digit recognition, we conducted experiments on the MFHD-D subset using the CNN and vision transformer-based models described above. Furthermore, we applied these models to the MNIST, DIDA, and USPS datasets to assess the relative strength of the MFHD-D dataset through comparative analysis. The results of CNN-based experiments are presented in Table \ref{table:MFHD-CNN}, while the results of vision transformer-based models are shown in Table \ref{table:MFHD-TRANS}. Among CNN-based models, the highest accuracy and F1 score were achieved on the MFHD-D dataset using the EfficientNet-B0 model. In transformer-based experiments, the BEiT model yielded the best performance on the MFHD-D dataset in terms of both accuracy and F1 score.

\begin{table}[!t]
\caption{Comparison of CNN-based models on various \textbf{digit recognition}  datasets.}
\begin{adjustbox}{width=.55\columnwidth,center}
    \begin{tabular}{llcc}
    \hline
    Datasets & Models & Test Accuracy (\%) & F1\_Score   \\
    \hline
     & ResNet & 83.66 &  0.83   \\
     {USPS} & EfficientNet &   89.54 & 0.90  \\
     & InceptionNet &   90.13 & 0.90  \\
    \hline
    
     & ResNet & 94.43 &  0.94   \\
     {DIDA} & EfficientNet &   95.30  & 0.95 \\
     & InceptionNet &   96.44 & 0.96  \\
    \hline

     & ResNet & 85.43 &  0.85   \\
    {MNIST} & EfficientNet &   88.31 & 0.88  \\
     & InceptionNet &   88.02 & 0.88  \\
    \hline
    
     & ResNet & 95.88 &  0.96   \\
     {\textbf{MFHD-D (Ours)}} & \textbf{EfficientNet} &   \textbf{97.84} & \textbf{0.98}  \\
     & InceptionNet &   97.39 & 0.97  \\
    \hline
    \end{tabular}%
  \label{table:MFHD-CNN}
  \end{adjustbox}
\end{table}%

\begin{table}[!t]
\caption{Comparison of vision transformer-based models on various \textbf{digit recognition} datasets.}
\begin{adjustbox}{width=0.55\columnwidth,center}
    \begin{tabular}{llcc}
    \hline
    Datasets & Models & Test Accuracy (\%) & F1\_Score   \\
    \hline
     & ViT & 92.08 &  0.92   \\
    {USPS} & DeiT &   91.08 & 0.91  \\
     & BEiT &   91.63 & 0.92  \\
    \hline
    
     & ViT & 95.85 &  0.96   \\
    {DIDA} & DeiT &   96.55 & 0.96  \\
     & BEiT &   97.12 & 0.97  \\
    \hline

     & ViT & 89.50 &  0.89 \\
    {MNIST} & DeiT &   88.93 & 0.89  \\
     & BEiT &   90.07 & 0.90  \\
    \hline
    
     & ViT & 96.86 &  0.97   \\
    {\textbf{MFHD-D (Ours)}} & DeiT &   97.63 & 0.98  \\
     & \textbf{BEiT} &   \textbf{98.97} & \textbf{0.98}  \\
    \hline
    \end{tabular}%
  \label{table:MFHD-TRANS}
  \end{adjustbox}
\end{table}%

\subsection{Experiments on Turkish Handwritten Letters (MFHD-TR)}
In this section, we conducted recognition experiments on Turkish handwritten characters using lowercase letters (MFHD-TRL) and uppercase letters (MFHD-TRU), employing the methods described in the previous section. Both the MFHD-TRL and MFHD-TRU datasets consist of 29 classes and 580,000 character images each. For each dataset, 80\% of the data was used for training and the remaining 20\% for testing. The classification results are presented in Table \ref{table:MFHDTR-CNN} and Table \ref{table:MFHDTR-TRANS}, corresponding to CNN-based and vision transformer-based models, respectively. 

\begin{table}[h!]
\caption{CNN-based recognition results on the MFHD-TR dataset (\textbf{Turkish handwritten letters}).}
\begin{adjustbox}{width=0.55\columnwidth,center}
    \begin{tabular}{llcc}
    \hline
    Datasets & Models & Test Accuracy (\%) & F1\_Score   \\
    \hline
     & ResNet & 88.32 &  0.88   \\
    {MFHD-TRL} & EfficientNet &   91.47 & 0.91  \\
     & InceptionNet &   90.73 & 0.91  \\
    \hline
    
     & ResNet & 96.82 &  0.97   \\
    {\textbf{MFHD-TRU}} & \textbf{EfficientNet} &   \textbf{98.25} & \textbf{0.98}  \\
     & InceptionNet &   98.05 & 0.97  \\
    \hline
    \end{tabular}%
  \label{table:MFHDTR-CNN}
  \end{adjustbox}
\end{table}%

Among CNN-based models, EfficientNet achieved the highest performance in the MFHD-TR dataset (\textit{cf.} Table \ref{table:MFHDTR-CNN}), while BEiT yielded the best results among transformer-based models (\textit{cf.}  Table \ref{table:MFHDTR-TRANS}). Overall, the MFHD-TRU dataset achieved higher accuracy than MFHD-TRL.

\begin{table}[htbp]
\caption{Transformer-based recognition results on the MFHD-TR dataset (\textbf{Turkish handwritten letters}).}
\tiny
\begin{adjustbox}{width=0.55\columnwidth,center}
    \begin{tabular}{llcc}
    \hline
    Datasets & Models & Test Accuracy (\%) & F1\_Score   \\
    \hline
     & ViT & 90.77 &  0.91   \\
     {MFHD-TRL} & DeiT &   91.55 & 0.92  \\
     & BEiT &   91.28 & 0.91  \\
    \hline
        
     & ViT & 98.29 &  0.98   \\
     {\textbf{MFHD-TRU}} & DeiT &   97.94 & 0.97  \\
     & \textbf{BEiT} &   \textbf{98.74} & \textbf{0.98}  \\
    \hline
    \end{tabular}%
  \label{table:MFHDTR-TRANS}
  \end{adjustbox}
\end{table}%

\subsection{Experiments Based on Gender and Educational Level Features from MFHD}

We used the MFHD-TRL, MFHD-TRU, and MFHD-D datasets to identify a person’s gender (male or female) and educational level (elementary school, middle school, high school, or postsecondary) based on their handwritten characters. The dataset consists of 20,000 forms, evenly distributed across gender (10,000 per class) and educational level (5,000 per class). For our experiments, 80\% of the data was used for training and the remaining 20\% for testing.

We applied both CNN-based and Transformer-based techniques to the MFHD-TRL dataset to perform classification by gender and educational level for each lowercase letter. The gender classification results are presented in Table \ref{table:GENDER_MFHD_L}, and the educational level classification results are shown in Table \ref{table:EDUCATION_MFHD_L}, for both model types. The average performance of each technique is visualized in the heatmap in Fig. \ref{FIG:Heat-L}.

\begin{table}[t!]
  \centering
  \caption{\textbf{Gender recognition} results on the MFHD-TRL dataset. Abbreviations used: (Chr) – character, (AVG) – average.}
    \scriptsize
    \begin{adjustbox}{width=0.6\columnwidth,center}
    \begin{tabular}{|c|ccc!{\vrule width 1pt}ccc|}
    \hline
    \multirow{3}{*}{\textbf{Chr}} & \multicolumn{6}{c|}{\textbf{Gender Test Accuracy (\%)}} \\
    \cline{2-7}
     & \multicolumn{3}{c!{\vrule width 1pt}}{\textbf{CNN Models}}
     & \multicolumn{3}{c|}{\textbf{Transformer Models}} \\
    \cline{2-7}
     & \textbf{ResNet} & \textbf{EfficientNet} & \textbf{InceptionNet}
     & \textbf{ViT} & \textbf{DeiT} & \textbf{BEiT} \\
    \hline
    \multicolumn{1}{|c|}{a} & 55,98 & 58,75 & 59,05 & 57,90 & 60,08 & 53,10 \\
    \multicolumn{1}{|c|}{b} & 56,45 & 59,00 & 59,70 & 61,10 & 61,75 & 58,45 \\
    \multicolumn{1}{|c|}{c} & 60,65 & 55,00 & 59,50 & 60,75 & 59,05 & 52,30 \\
    \multicolumn{1}{|c|}{ç} & 59,52 & 60,30 & 61,48 & 61,45 & 60,35 & 54,02 \\
    \multicolumn{1}{|c|}{d} & 61,50 & 59,75 & 61,70 & 61,67 & 62,42 & \textbf{59,55} \\
    \multicolumn{1}{|c|}{e} & \textbf{62,35} & 60,85 & 62,33 & 62,15 & 58,90 & 57,80 \\
    \multicolumn{1}{|c|}{f} & 61,23 & 60,70 & 58,42 & 59,15 & 61,02 & 55,30 \\
    \multicolumn{1}{|c|}{g} & 59,08 & 58,08 & 60,27 & 60,15 & 60,58 & 52,45 \\
    \multicolumn{1}{|c|}{ğ} & 60,83 & 59,25 & 61,45 & 60,42 & 61,60 & 56,80 \\
    \multicolumn{1}{|c|}{h} & 57,77 & 53,70 & 55,90 & 57,42 & 60,05 & 55,15 \\
    \multicolumn{1}{|c|}{ı} & 56,50 & 54,70 & 52,45 & 51,35 & 55,75 & 54,42 \\
    \multicolumn{1}{|c|}{i} & 57,48 & 56,17 & 55,90 & 56,35 & 58,90 & 53,20 \\
    \multicolumn{1}{|c|}{j} & 58,95 & 58,20 & 55,45 & 60,08 & 58,58 & 52,45 \\
    \multicolumn{1}{|c|}{k} & 59,92 & 56,77 & 57,80 & 61,45 & 60,77 & 54,40 \\
    \multicolumn{1}{|c|}{l} & 54,70 & 53,52 & 55,05 & 53,35 & 53,95 & 52,05 \\
    \multicolumn{1}{|c|}{m} & 59,77 & 58,65 & 60,40 & 59,65 & 58,95 & 50,77 \\
    \multicolumn{1}{|c|}{n} & 58,25 & 60,08 & 59,83 & 60,85 & 59,70 & 51,67 \\
    \multicolumn{1}{|c|}{o} & 59,55 & 60,12 & 60,98 & 60,55 & 60,88 & 55,73 \\
    \multicolumn{1}{|c|}{ö} & 61,77 & 60,70 & 61,10 & 61,65 & 61,65 & 53,23 \\
    \multicolumn{1}{|c|}{p} & 58,27 & 56,42 & 55,65 & 58,88 & 58,55 & 51,50 \\
    \multicolumn{1}{|c|}{r} & 58,30 & 59,58 & 60,27 & 59,77 & 60,42 & 56,38 \\
    \multicolumn{1}{|c|}{s} & 60,73 & 60,08 & 59,98 & 62,48 & 62,50 & 58,60 \\
    \multicolumn{1}{|c|}{ş} & 59,83 & 55,27 & 63,48 & 59,00 & 62,05 & 55,83 \\
    \multicolumn{1}{|c|}{t} & 58,42 & 56,25 & 59,27 & 55,83 & 59,98 & 57,05 \\
    \multicolumn{1}{|c|}{u} & 59,62 & 58,27 & 61,30 & 61,38 & 61,65 & 53,90 \\
    \multicolumn{1}{|c|}{ü} & 61,02 & \textbf{61,60} & \textbf{63,55} & \textbf{63,27} & \textbf{63,95} & 58,30 \\
    \multicolumn{1}{|c|}{v} & 58,05 & 56,08 & 57,98 & 59,05 & 59,10 & 57,05 \\
    \multicolumn{1}{|c|}{y} & 58,33 & 57,48 & 58,95 & 58,62 & 59,27 & 52,02 \\
    \multicolumn{1}{|c|}{z} & 60,50 & 60,92 & 62,45 & 56,55 & 61,45 & 57,62 \\
    \hline
    \textbf{AVG} & 59,15 & 58,15 & 59,37 & 59,39 & \textbf{60,13} & 54,87 \\
    \hline
    \end{tabular}%
  \label{table:GENDER_MFHD_L}%
  \end{adjustbox}
\end{table}%

\begin{table}[t!]
  \centering
  \caption{\textbf{Educational level recognition} results on the MFHD-TRL dataset. Abbreviations used: (Chr) – character, (AVG) – average.}
    \scriptsize
    \begin{adjustbox}{width=0.6\columnwidth,center}
    \begin{tabular}{|c|ccc!{\vrule width 1pt}ccc|}
    \hline
    \multirow{3}{*}{\textbf{Chr}} & \multicolumn{6}{c|}{\textbf{Education Test Accuracy (\%)}} \\
    \cline{2-7}
     & \multicolumn{3}{c!{\vrule width 1pt}}{\textbf{CNN Models}}
     & \multicolumn{3}{c|}{\textbf{Transformer Models}} \\
    \cline{2-7}
     & \textbf{ResNet} & \textbf{EfficientNet} & \textbf{InceptionNet}
     & \textbf{ViT} & \textbf{DeiT} & \textbf{BEiT} \\
    \hline
    \multicolumn{1}{|c|}{a} & 38,62 & 37,62 & 43,55 & 41,88 & 42,75 & 43,70 \\
    \multicolumn{1}{|c|}{b} & 38,70 & 40,52 & 43,02 & 39,75 & 44,88 & 42,45 \\
    \multicolumn{1}{|c|}{c} & 43,40 & 43,42 & 46,45 & 47,83 & 47,98 & 48,67 \\
    \multicolumn{1}{|c|}{ç} & 45,83 & \textbf{47,42} & 44,88 & 43,48 & 48,33 & 40,92 \\
    \multicolumn{1}{|c|}{d} & 45,62 & 43,77 & 45,90 & 45,62 & 47,55 & 50,00 \\
    \multicolumn{1}{|c|}{e} & 43,88 & 43,65 & 44,80 & 46,62 & 47,80 & 46,00 \\
    \multicolumn{1}{|c|}{f} & \textbf{47,75} & 45,90 & \textbf{48,58} & 47,88 & \textbf{50,35} & 40,83 \\
    \multicolumn{1}{|c|}{g} & 38,77 & 40,23 & 44,23 & 43,95 & 44,10 & 33,35 \\
    \multicolumn{1}{|c|}{ğ} & 44,67 & 41,65 & 45,88 & 47,20 & 46,80 & 46,60 \\
    \multicolumn{1}{|c|}{h} & 39,88 & 38,60 & 38,60 & 41,08 & 40,02 & 41,85 \\
    \multicolumn{1}{|c|}{ı} & 29,43 & 30,32 & 31,48 & 31,27 & 34,40 & 26,38 \\
    \multicolumn{1}{|c|}{i} & 38,52 & 38,35 & 38,58 & 38,45 & 38,67 & 39,73 \\
    \multicolumn{1}{|c|}{j} & 43,25 & 38,75 & 45,12 & 46,30 & 45,98 & 47,52 \\
    \multicolumn{1}{|c|}{k} & 45,00 & 46,50 & 47,55 & 46,38 & 48,67 & 49,20 \\
    \multicolumn{1}{|c|}{l} & 40,35 & 39,15 & 41,73 & 41,12 & 41,33 & 42,15 \\
    \multicolumn{1}{|c|}{m} & 35,58 & 34,20 & 34,80 & 37,92 & 38,90 & 33,05 \\
    \multicolumn{1}{|c|}{n} & 38,23 & 39,02 & 38,67 & 39,27 & 40,00 & 35,23 \\
    \multicolumn{1}{|c|}{o} & 34,90 & 37,65 & 35,98 & 38,42 & 35,33 & 32,27 \\
    \multicolumn{1}{|c|}{ö} & 42,58 & 43,55 & 45,02 & 45,77 & 45,08 & 41,95 \\
    \multicolumn{1}{|c|}{p} & 41,17 & 40,67 & 43,00 & 44,77 & 46,33 & 44,23 \\
    \multicolumn{1}{|c|}{r} & 38,70 & 38,67 & 42,50 & 43,17 & 44,08 & 43,75 \\
    \multicolumn{1}{|c|}{s} & 43,77 & 42,80 & 46,27 & 46,70 & 48,62 & 47,75 \\
    \multicolumn{1}{|c|}{ş} & 45,70 & 44,45 & 48,52 & \textbf{48,42} & 49,98 & \textbf{51,67} \\
    \multicolumn{1}{|c|}{t} & 42,02 & 41,38 & 45,33 & 46,15 & 44,88 & 36,33 \\
    \multicolumn{1}{|c|}{u} & 36,90 & 36,20 & 38,15 & 38,65 & 35,30 & 30,68 \\
    \multicolumn{1}{|c|}{ü} & 39,77 & 37,58 & 40,60 & 41,77 & 42,08 & 43,30 \\
    \multicolumn{1}{|c|}{v} & 34,92 & 33,70 & 35,77 & 37,00 & 36,92 & 31,55 \\
    \multicolumn{1}{|c|}{y} & 39,92 & 38,92 & 41,85 & 44,67 & 44,88 & 44,88 \\
    \multicolumn{1}{|c|}{z} & 43,30 & 43,88 & 46,50 & 46,73 & 47,90 & 44,00 \\
    \hline
    \textbf{AVG} & 40,73 & 40,29 & 42,53 & 43,04 & \textbf{43,79} & 41,38 \\
    \hline
    \end{tabular}%
  \label{table:EDUCATION_MFHD_L}%
  \end{adjustbox}
\end{table}%

\begin{figure}[ht]
	\centering
	\includegraphics[scale=.5]{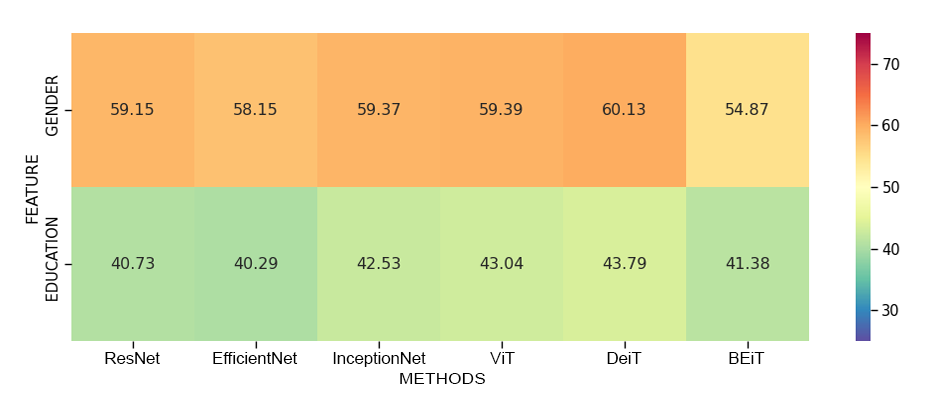}
	\caption{Average classification accuracies (\%)  (from Table \ref{table:GENDER_MFHD_L} and Table \ref{table:EDUCATION_MFHD_L})  obtained on the MFHD-TRL dataset. Column labels represent the applied model, and the row labels correspond to the features Gender and Education.}
	\label{FIG:Heat-L}
\end{figure}

To identify gender and educational level based on uppercase letters, we applied the same techniques to the MFHD-TRU dataset. The gender classification results are presented in Table \ref{table:GENDER_MFHD_U}, and the educational level classification results are provided in Table \ref{table:EDUCATION_MFHD_U}, again for both CNN-based and Transformer-based methods. The corresponding heatmap with average performance results is shown in Fig. \ref{FIG:Heat-U}.

We also extended our experiments to handwritten digits using the MFHD-D dataset. Gender classification results are reported in Table \ref{table:GENDER_MFHD_D}, and educational level classification results are presented in Table \ref{table:EDUCATION_MFHD_D}. The average results across all techniques are visualized in Fig. \ref{FIG:Heat-D}.

An analysis of the experiments conducted on the MFHD-TRL, MFHD-TRU, and MFHD-D datasets reveals that the best performance in educational level classification was achieved using the BEiT model on the MFHD-TRU dataset, while the lowest performance was observed with the EfficientNet model on the MFHD-TRL dataset (\textit{cf.} Fig. \ref{FIG:Heat-L}, Fig. \ref{FIG:Heat-U}, and Fig. \ref{FIG:Heat-D}). For gender classification, the highest performance was obtained using the DeiT model in the MFHD-D dataset, while the lowest performance was recorded with the BEiT model on the MFHD-TRL dataset (\textit{cf.} Fig. \ref{FIG:Heat-L}, Fig. \ref{FIG:Heat-D}).

\section{Discussion}
In this section, we analyze the experiments conducted on the MFHD dataset, compare the results with those obtained from the widely used MNIST, DIDA, and USPS datasets, and evaluate the consistency of the applied methods.

The MNIST dataset was collected from 500 participants, while the number of participants in the DIDA and USPS datasets is unspecified. Due to MNIST’s limited participant pool, the presence of multiple characters of the same class written by the same individuals, combined with class imbalance, may introduce bias in handwriting recognition models toward certain characters. In contrast, the MFHD-D dataset comprises 200,000 character images collected from 20,000 participants, with an equal number of characters per class, enabling a more balanced and objective evaluation for classification tasks.

As shown in Table \ref{table:MFHD-CNN} and Table \ref{table:MFHD-TRANS}, the MFHD-D dataset yields the highest performance in both CNN-based and Transformer-based experiments for handwritten digit recognition. When comparing the MFHD-TR results in Table \ref{table:MFHDTR-CNN} and Table \ref{table:MFHDTR-TRANS}, we observe that Transformer-based methods outperform CNN-based models.

The experiments on gender and educational level classification across the three datasets (Fig. \ref{FIG:Heat-L}, Fig. \ref{FIG:Heat-U}, Fig. \ref{FIG:Heat-D}) show consistent results between CNN-based and Transformer-based methods. Moreover, the average classification accuracy for gender is higher than for educational level. We attribute this to the likelihood that participants' handwriting reflects gender-related features more distinctly than educational level. Based on our findings, we believe the MFHD-D dataset serves as a reliable benchmark for handwriting recognition studies, yielding consistent and generalizable results.

\begin{table}[t!]
  \centering
  \caption{\textbf{Gender recognition} results on the MFHD-TRU dataset. Abbreviations used: (Chr) – character,  (AVG) – average.}\  
  \scriptsize
  \begin{adjustbox}{width=0.6\columnwidth,center}
    \begin{tabular}{|c|ccc!{\vrule width 1pt}ccc|}
    \hline
    \multirow{3}{*}{\textbf{Chr}} & \multicolumn{6}{c|}{\textbf{Gender Test Accuracy (\%)}} \\
    \cline{2-7}
     & \multicolumn{3}{c!{\vrule width 1pt}}{\textbf{CNN Models}}
     & \multicolumn{3}{c|}{\textbf{Transformer Models}} \\
    \cline{2-7}
     & \textbf{ResNet} & \textbf{EfficientNet} & \textbf{InceptionNet}
     & \textbf{ViT} & \textbf{DeiT} & \textbf{BEiT} \\
    \hline
    \multicolumn{1}{|c|}{A} & 57,30 & 56,85 & 58,40 & 57,17 & 58,50 & 53,48 \\
    \multicolumn{1}{|c|}{B} & \textbf{62,55} & 58,27 & 62,73 & 63,10 & 62,73 & 57,80 \\
    \multicolumn{1}{|c|}{C} & 61,30 & 59,10 & 60,52 & 60,60 & 61,45 & 52,98 \\
    \multicolumn{1}{|c|}{Ç} & 61,20 & 59,38 & 61,55 & 61,80 & 61,10 & 59,88 \\
    \multicolumn{1}{|c|}{D} & 60,80 & 58,62 & 60,25 & 60,10 & 61,52 & 57,08 \\
    \multicolumn{1}{|c|}{E} & 58,73 & 59,20 & 59,90 & 54,33 & 60,65 & 57,00 \\
    \multicolumn{1}{|c|}{F} & 57,42 & 57,60 & 59,08 & 56,60 & 57,83 & 55,58 \\
    \multicolumn{1}{|c|}{G} & 56,62 & 55,77 & 59,40 & 58,88 & 60,25 & 51,90 \\
    \multicolumn{1}{|c|}{Ğ} & 59,67 & 59,58 & 58,70 & 60,00 & 61,35 & 56,90 \\
    \multicolumn{1}{|c|}{H} & 57,62 & 57,70 & 58,62 & 59,70 & 59,98 & 57,60 \\
    \multicolumn{1}{|c|}{I} & 56,05 & 53,70 & 58,12 & 55,33 & 55,27 & 52,40 \\
    \multicolumn{1}{|c|}{İ} & 54,92 & 56,27 & 55,45 & 57,67 & 57,10 & 52,98 \\
    \multicolumn{1}{|c|}{J} & 57,42 & 54,75 & 58,10 & 58,30 & 59,12 & 52,98 \\
    \multicolumn{1}{|c|}{K} & 59,83 & 60,10 & 60,75 & 62,30 & 61,85 & 55,33 \\
    \multicolumn{1}{|c|}{L} & 58,15 & 57,12 & 54,62 & 60,02 & 59,10 & 57,17 \\
    \multicolumn{1}{|c|}{M} & 59,90 & 58,62 & 60,80 & 59,67 & 61,27 & 59,77 \\
    \multicolumn{1}{|c|}{N} & 60,73 & 60,77 & 61,00 & 58,02 & 61,15 & 56,12 \\
    \multicolumn{1}{|c|}{O} & 57,77 & 59,15 & 59,20 & 61,67 & 62,35 & 50,95 \\
    \multicolumn{1}{|c|}{Ö} & 62,38 & \textbf{63,90} & \textbf{65,50} & \textbf{64,25} & \textbf{65,90} & 59,30 \\
    \multicolumn{1}{|c|}{P} & 55,05 & 57,10 & 59,30 & 59,10 & 58,23 & 54,70 \\
    \multicolumn{1}{|c|}{R} & 60,30 & 60,62 & 61,48 & 60,20 & 60,27 & 55,75 \\
    \multicolumn{1}{|c|}{S} & 59,35 & 61,60 & 61,65 & 61,48 & 61,88 & 53,48 \\
    \multicolumn{1}{|c|}{Ş} & 61,05 & 61,52 & 60,98 & 62,48 & 61,98 & 60,10 \\
    \multicolumn{1}{|c|}{T} & 58,38 & 56,25 & 58,23 & 58,52 & 60,25 & 56,83 \\
    \multicolumn{1}{|c|}{U} & 58,95 & 57,42 & 57,15 & 57,77 & 60,05 & 52,70 \\
    \multicolumn{1}{|c|}{Ü} & 62,17 & 59,88 & 62,38 & 62,60 & 63,58 & \textbf{63,90} \\
    \multicolumn{1}{|c|}{V} & 58,00 & 57,42 & 61,08 & 59,77 & 61,08 & 57,67 \\
    \multicolumn{1}{|c|}{Y} & 58,15 & 57,33 & 54,75 & 57,95 & 56,05 & 55,67 \\
    \multicolumn{1}{|c|}{Z} & 58,67 & 59,85 & 60,62 & 60,67 & 58,70 & 54,60 \\
    \hline
    \textbf{AVG} & 58,98 & 58,46 & 59,67 & 59,66 & \textbf{60,36} & 55,95 \\
    \hline
    \end{tabular}%
  \label{table:GENDER_MFHD_U}%
  \end{adjustbox}
\end{table}%

\

\textbf{Theoretical Implications:}
Our experimental results contribute to the theoretical understanding of handwriting analysis in two significant ways. First, by evaluating CNN-based and Transformer-based models on MFHD-D, as well as existing datasets (DIDA, USPS, and MNIST), we demonstrate that dataset representativeness significantly affects recognition consistency. MFHD-D, collected from 20,000 demographically balanced individuals, yields the highest accuracy rates for CNNs and stable results for Transformers, thereby establishing itself as a robust benchmark for evaluating handwriting recognition models. Second, our findings affirm that demographic characteristics—such as gender and education level—can be inferred from a single handwritten character with reasonable accuracy. This opens new theoretical avenues for research in pattern recognition, cognitive computing, and social signal processing by highlighting the latent socio-demographic information embedded in handwriting.

\

\textbf{Practical Implications:}
The MFHD dataset offers a valuable resource not only for advancing handwriting recognition systems but also for a wide range of interdisciplinary applications. The ability to infer demographic attributes from handwriting introduces new possibilities in areas such as forensics, where handwriting may be the only available evidence; biometrics, for enhancing writer profiling systems; and historical document analysis, for inferring characteristics of unidentified authors. Furthermore, the dataset’s scale and diversity make it particularly suitable for training models that aim to be culturally adaptive and demographically inclusive. Beyond computer vision and machine learning, MFHD may also support research in education, psychology, and the digital humanities, where handwriting continues to serve as a rich source of behavioral and contextual data.

\begin{table}[t!]
  \centering
  \caption{\textbf{Educational level recognition} results on the MFHD-TRU dataset. Abbreviations used: (Chr) – character,  (AVG) – average.}
    \scriptsize
    \begin{adjustbox}{width=0.6\columnwidth,center}
    \begin{tabular}{|c|ccc!{\vrule width 1pt}ccc|}
    \hline
    \multirow{3}{*}{\textbf{Chr}} & \multicolumn{6}{c|}{\textbf{Education Test Accuracy (\%)}} \\
    \cline{2-7}
     & \multicolumn{3}{c!{\vrule width 1pt}}{\textbf{CNN Models}}
     & \multicolumn{3}{c|}{\textbf{Transformer Models}} \\
    \cline{2-7}
     & \textbf{ResNet} & \textbf{EfficientNet} & \textbf{InceptionNet}
     & \textbf{ViT} & \textbf{DeiT} & \textbf{BEiT} \\
    \hline
    \multicolumn{1}{|c|}{A} & 41,55 & 40,25 & 43,17 & 47,20 & 44,77 & 48,52 \\
    \multicolumn{1}{|c|}{B} & 47,73 & \textbf{49,85} & 50,77 & \textbf{52,05} & \textbf{52,02} & \textbf{54,65} \\
    \multicolumn{1}{|c|}{C} & 42,25 & 43,70 & 45,58 & 47,10 & 48,00 & 47,58 \\
    \multicolumn{1}{|c|}{Ç} & 45,55 & 46,67 & 47,80 & 49,38 & 49,17 & 48,70 \\
    \multicolumn{1}{|c|}{D} & 43,73 & 47,33 & 47,90 & 49,12 & 48,58 & 50,23 \\
    \multicolumn{1}{|c|}{E} & 48,35 & 48,90 & 49,65 & 51,00 & 51,50 & 52,60 \\
    \multicolumn{1}{|c|}{F} & 46,77 & 44,60 & 49,12 & 49,25 & 50,27 & 51,92 \\
    \multicolumn{1}{|c|}{G} & 42,60 & 43,23 & 44,73 & 43,58 & 44,75 & 45,45 \\
    \multicolumn{1}{|c|}{Ğ} & 46,92 & 46,45 & 48,12 & 50,10 & 47,52 & 51,40 \\
    \multicolumn{1}{|c|}{H} & 39,67 & 38,42 & 43,00 & 40,48 & 40,30 & 37,52 \\
    \multicolumn{1}{|c|}{I} & 34,70 & 34,25 & 32,77 & 34,85 & 34,48 & 37,17 \\
    \multicolumn{1}{|c|}{İ} & 40,73 & 38,30 & 41,58 & 41,35 & 41,30 & 42,00 \\
    \multicolumn{1}{|c|}{J} & 43,23 & 39,23 & 43,20 & 44,75 & 40,90 & 43,92 \\
    \multicolumn{1}{|c|}{K} & 45,27 & 49,05 & 49,33 & 49,15 & 47,98 & 52,52 \\
    \multicolumn{1}{|c|}{L} & 44,88 & 43,23 & 47,60 & 46,88 & 47,35 & 49,27 \\
    \multicolumn{1}{|c|}{M} & 45,10 & 45,23 & 47,95 & 47,48 & 48,70 & 47,92 \\
    \multicolumn{1}{|c|}{N} & 43,90 & 45,52 & 46,12 & 48,12 & 45,92 & 49,23 \\
    \multicolumn{1}{|c|}{O} & 37,08 & 34,00 & 38,20 & 37,83 & 39,70 & 36,35 \\
    \multicolumn{1}{|c|}{Ö} & 43,85 & 41,83 & 47,12 & 46,17 & 46,48 & 47,55 \\
    \multicolumn{1}{|c|}{P} & 42,52 & 42,77 & 47,42 & 48,88 & 49,00 & 51,05 \\
    \multicolumn{1}{|c|}{R} & \textbf{48,40} & 48,20 & \textbf{53,02} & 51,23 & 50,15 & 52,92 \\
    \multicolumn{1}{|c|}{S} & 43,62 & 45,92 & 45,42 & 47,73 & 47,92 & 48,33 \\
    \multicolumn{1}{|c|}{Ş} & 46,90 & 46,27 & 48,65 & 50,55 & 49,35 & 52,05 \\
    \multicolumn{1}{|c|}{T} & 44,52 & 43,88 & 43,50 & 44,80 & 44,55 & 46,38 \\
    \multicolumn{1}{|c|}{U} & 41,27 & 38,38 & 44,17 & 43,83 & 44,98 & 41,00 \\
    \multicolumn{1}{|c|}{Ü} & 42,60 & 43,15 & 45,38 & 45,98 & 44,90 & 48,40 \\
    \multicolumn{1}{|c|}{V} & 39,80 & 36,62 & 40,75 & 38,90 & 41,20 & 42,73 \\
    \multicolumn{1}{|c|}{Y} & 44,25 & 43,77 & 41,85 & 45,23 & 46,83 & 48,67 \\
    \multicolumn{1}{|c|}{Z} & 43,15 & 41,35 & 43,77 & 46,48 & 45,33 & 49,12 \\
    \hline
    \textbf{AVG} & 43,48 & 43,12 & 45,44 & 46,19 & 46,00 & \textbf{47,42} \\
    \hline
    \end{tabular}%
  \label{table:EDUCATION_MFHD_U}%
  \end{adjustbox}
\end{table}%

\begin{figure}[ht]
	\centering
	\includegraphics[scale=.5]{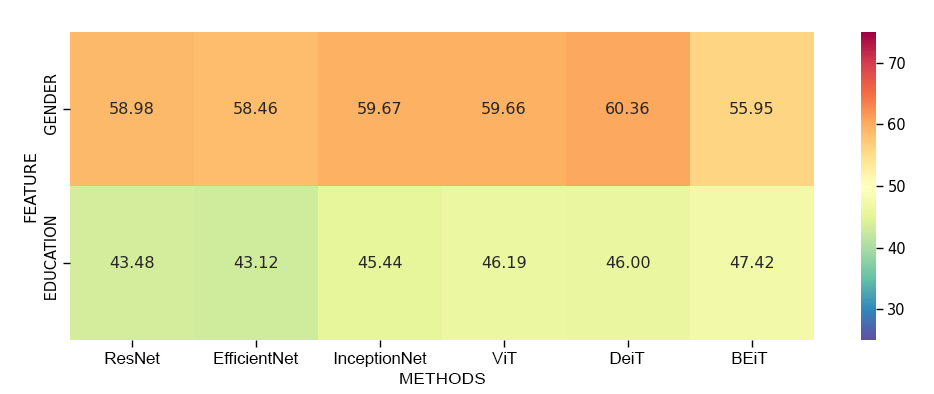}
	\caption{
    Average classification accuracies (\%)  (from  Table \ref{table:GENDER_MFHD_U} and Table \ref{table:EDUCATION_MFHD_U})  obtained on the MFHD-TRU dataset. Column labels represent the applied model, and the row labels correspond to the features Gender and Education.}
	\label{FIG:Heat-U}
\end{figure}

\section{Conclusion}
In this study, we introduced the MFHD-D and MFHD-TR datasets for handwritten digit and Turkish letter recognition, as well as for the extraction of gender and educational level features. The MFHD dataset was ethically collected from 20,000 individuals and organized into three subsets: lowercase letters, uppercase letters, and digits. We conducted character recognition and gender/education classification experiments on these datasets using widely adopted CNN-based and Transformer-based methods.

We compared the performance of MFHD-D in digit recognition with the established MNIST, DIDA, and USPS benchmark datasets. Our analysis demonstrated the strengths of the MFHD datasets and confirmed that MFHD-D provides a higher recognition rate than the existing benchmarks.

Notably, our current experiments focus on single-character classification for both character recognition and demographic attribute inference. As future work, we aim to explore the use of sequential models on the MFHD dataset to enable word- and sentence-level classification for gender and educational level prediction.

\begin{table}[t!]
  \centering
  \caption{\textbf{Gender recognition} results on the MFHD-D dataset. Abbreviations used: (Chr) – character, (AVG) – average.}
  \scriptsize
  \begin{adjustbox}{width=0.6\columnwidth,center}
    \begin{tabular}{|c|ccc!{\vrule width 1pt}ccc|}
    \hline
    \multirow{3}{*}{\textbf{Chr}} & \multicolumn{6}{c|}{\textbf{Gender Test Accuracy (\%)}} \\
    \cline{2-7}
     & \multicolumn{3}{c!{\vrule width 1pt}}{\textbf{CNN Models}}
     & \multicolumn{3}{c|}{\textbf{Transformer Models}} \\
    \cline{2-7}
     & \textbf{ResNet} & \textbf{EfficientNet} & \textbf{InceptionNet}
     & \textbf{ViT} & \textbf{DeiT} & \textbf{BEiT} \\
    \hline
    \multicolumn{1}{|c|}{0} & 58,00 & 57,90 & 58,77 & 58,73 & 59,10 & 53,23 \\
    \multicolumn{1}{|c|}{1} & 59,00 & 59,98 & 58,95 & 60,92 & 61,45 & 56,60 \\
    \multicolumn{1}{|c|}{2} & \textbf{64,08} & \textbf{62,73} & 63,35 & \textbf{63,35} & \textbf{64,67} & 55,35 \\
    \multicolumn{1}{|c|}{3} & 59,17 & 58,98 & 61,48 & 61,98 & 61,90 & 53,40 \\
    \multicolumn{1}{|c|}{4} & 59,50 & 59,75 & 58,60 & 59,38 & 61,52 & 56,02 \\
    \multicolumn{1}{|c|}{5} & 60,08 & 60,30 & 59,80 & 53,75 & 61,02 & 54,40 \\
    \multicolumn{1}{|c|}{6} & 59,92 & 59,92 & 60,77 & 60,02 & 60,55 & 57,77 \\
    \multicolumn{1}{|c|}{7} & 59,00 & 58,77 & 60,70 & 58,85 & 57,38 & 57,52 \\
    \multicolumn{1}{|c|}{8} & 55,73 & 60,65 & 60,75 & 56,33 & 62,33 & 57,48 \\
    \multicolumn{1}{|c|}{9} & 63,10 & 60,27 & \textbf{65,00} & 62,25 & 62,65 & \textbf{58,73} \\
    \hline
    \textbf{AVG} & 59,76 & 59,93 & 60,82 & 59,56 & \textbf{61,26} & 56,05 \\
    \hline
    \end{tabular}%
  \label{table:GENDER_MFHD_D}%
  \end{adjustbox}
\end{table}%

\begin{table}[t!]
  \centering
  \caption{\textbf{Educational level recognition} results on the MFHD-D dataset.
Abbreviations used: (Chr) – character, (AVG) – average.
}
  \scriptsize
  \begin{adjustbox}{width=0.6\columnwidth,center}
    \begin{tabular}{|c|ccc!{\vrule width 1pt}ccc|}
    \hline
    \multirow{3}{*}{\textbf{Chr}} & \multicolumn{6}{c|}{\textbf{Education Test Accuracy (\%)}} \\
    \cline{2-7}
     & \multicolumn{3}{c!{\vrule width 1pt}}{\textbf{CNN Models}}
     & \multicolumn{3}{c|}{\textbf{Transformer Models}} \\
    \cline{2-7}
     & \textbf{ResNet} & \textbf{EfficientNet} & \textbf{InceptionNet}
     & \textbf{ViT} & \textbf{DeiT} & \textbf{BEiT} \\
    \hline
    \multicolumn{1}{|c|}{0} & 36,10 & 35,95 & 37,10 & 36,15 & 39,02 & 37,40 \\
    \multicolumn{1}{|c|}{1} & 46,85 & 45,75 & 47,12 & 46,90 & \textbf{49,27} & \textbf{48,95} \\
    \multicolumn{1}{|c|}{2} & 43,38 & 41,12 & 44,60 & 47,05 & 47,25 & 48,70 \\
    \multicolumn{1}{|c|}{3} & \textbf{47,17} & \textbf{47,25} & \textbf{47,88} & \textbf{48,62} & 48,27 & 48,60 \\
    \multicolumn{1}{|c|}{4} & 42,33 & 43,02 & 42,73 & 46,90 & 45,62 & 41,48 \\
    \multicolumn{1}{|c|}{5} & 44,40 & 45,35 & 41,77 & 47,05 & 48,02 & 45,23 \\
    \multicolumn{1}{|c|}{6} & 40,02 & 40,52 & 41,23 & 40,67 & 42,60 & 39,33 \\
    \multicolumn{1}{|c|}{7} & 42,33 & 40,05 & 43,83 & 45,80 & 46,98 & 46,12 \\
    \multicolumn{1}{|c|}{8} & 43,25 & 40,90 & 41,52 & 43,98 & 45,35 & 47,50 \\
    \multicolumn{1}{|c|}{9} & 42,92 & 43,98 & 45,52 & 47,02 & 44,08 & 47,05 \\
    \hline
    \textbf{AVG} & 42,88 & 42,39 & 43,33 & 45,01 & \textbf{45,65} & 45,04 \\
    \hline
    \end{tabular}%
  \label{table:EDUCATION_MFHD_D}%
  \end{adjustbox}
\end{table}%

\begin{figure}[ht!]
	\centering
	\includegraphics[scale=.5]{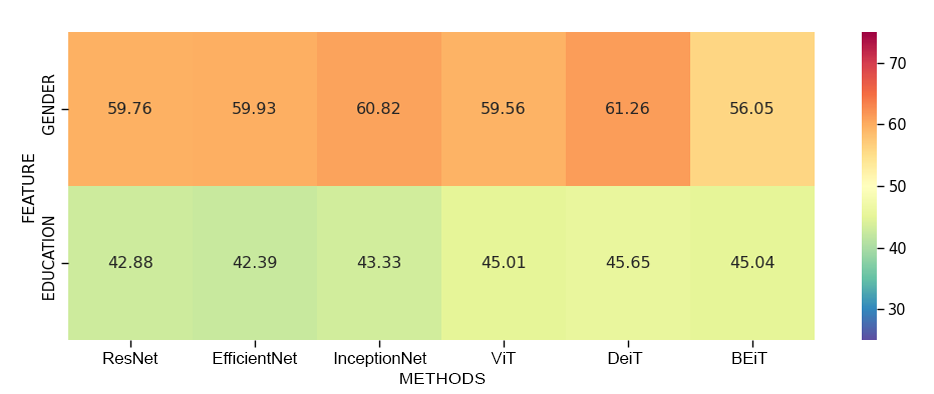}
	\caption{ 
    Average classification accuracies (\%)  (from  Table \ref{table:GENDER_MFHD_D} and Table \ref{table:EDUCATION_MFHD_D})  obtained on the dataset MFHD-D dataset. Column labels represent the applied model, and the row labels correspond to the features Gender and Education.}
	\label{FIG:Heat-D}
\end{figure}

\section*{Declaration of competing interest / Conflict of interest}
The authors declare that they have no known competing financial interests or personal relationships that could have appeared to influence the work reported in this paper.

\section*{Acknowledgment}
The authors extend their sincere thanks to the Ministry of National Education of the Republic of Türkiye (MEB) and Harran University for their support in collecting handwritten character forms.

\section*{Data availability}
The dataset benchmarking resources are publicly available at \url{https://github.com/mtutar/MFHD}.


\bibliographystyle{unsrtnat}
\bibliography{references}  

@article{toselli2004integrated,
  title={Integrated handwriting recognition and interpretation using finite-state models},
  author={Toselli, Alejandro H and Juan, Alfons and Gonz{\'a}lez, Jorge and Salvador, Ismael and Vidal, Enrique and Casacuberta, Francisco and Keysers, Daniel and Ney, Hermann},
  journal={International Journal of Pattern Recognition and Artificial Intelligence},
  volume={18},
  number={04},
  pages={519--539},
  year={2004},
  publisher={World Scientific}
}

@inproceedings{espana2004spartacus,
  title={The SPARTACUS-Database: A Spanish sentence database for offline handwriting recognition},
  author={Espana, Salvador and Castro, Mar{\i}a Jos{\'e} and Hidalgo, Jos{\'e} Luis},
  booktitle={Proceedings of the 4th International Conference on Language Resources and Evaluation (LREC 2004)},
  pages={227--230},
  year={2004}
}

@inproceedings{arvanitopoulos2017handwritten,
  title={A handwritten french dataset for word spotting: CFRAMUZ},
  author={Arvanitopoulos, Nikolaos and Chevassus, Gaspard and Maggetti, Daniele and S{\"u}sstrunk, Sabine},
  booktitle={Proceedings of the 4th International Workshop on Historical Document Imaging and Processing},
  pages={25--30},
  year={2017}
}

@article{nurseitov2021handwritten,
  title={Handwritten Kazakh and Russian (HKR) database for text recognition},
  author={Nurseitov, Daniyar and Bostanbekov, Kairat and Kurmankhojayev, Daniyar and Alimova, Anel and Abdallah, Abdelrahman and Tolegenov, Rassul},
  journal={Multimedia Tools and Applications},
  volume={80},
  number={21},
  pages={33075--33097},
  year={2021},
  publisher={Springer}
}

@article{grother1995nist,
  title={NIST special database 19},
  author={Grother, Patrick J},
  journal={Handprinted forms and characters database, National Institute of Standards and Technology (1995)},
  volume={10},
  year={1995},
}

@article{lecun1998gradient,
  title={Gradient-based learning applied to document recognition},
  author={LeCun, Yann and Bottou, L{\'e}on and Bengio, Yoshua and Haffner, Patrick},
  journal={Proceedings of the IEEE},
  volume={86},
  number={11},
  pages={2278--2324},
  year={1998},
  publisher={Ieee}
}

@article{grother2016nist,
  title={NIST special database 19. NIST handprinted forms and characters database (2016)},
  author={Grother, Patrick J and others},
  year={2016},
}

@article{grother2017nist,
  title={NIST special database 19. NIST handprinted forms and characters database (2017)},
  author={Grother, Patrick J},
  year={2017},
  publisher={Patrick J. Grother}
}

@inproceedings{cohen2017emnist,
  title={EMNIST: Extending MNIST to handwritten letters},
  author={Cohen, Gregory and Afshar, Saeed and Tapson, Jonathan and Van Schaik, Andre},
  booktitle={2017 international joint conference on neural networks (IJCNN)},
  pages={2921--2926},
  year={2017},
  organization={IEEE}
}

@article{thoma2017hasyv2,
  title={The hasyv2 dataset},
  author={Thoma, Martin},
  journal={arXiv preprint arXiv:1701.08380},
  year={2017}
}

@inproceedings{camastra2006offline,
  title={Offline Cursive Character Challenge: a New Benchmark for Machine Learning and Pattern Recognition Algorithms.},
  author={Camastra, Francesco and Spinetti, Marco and Vinciarelli, Alessandro},
  booktitle={18th International Conference on Pattern Recognition (ICPR'06)},
  volume={2},
  pages={913--916},
  year={2006},
  organization={IEEE}
}

@inproceedings{el2007two,
  title={A Two-Stage System for Arabic Handwritten Digit Recognition Tested on a New Large Database.},
  author={El-Sherif, Ezzat Ali and Abdelazeem, Sherif},
  booktitle={Artificial intelligence and pattern recognition},
  pages={237--242},
  year={2007}
}

@inproceedings{mahmoud2012khatt,
  title={Khatt: Arabic offline handwritten text database},
  author={Mahmoud, Sabri A and Ahmad, Irfan and Alshayeb, Mohammad and Al-Khatib, Wasfi G and Parvez, Mohammad Tanvir and Fink, Gernot A and M{\"a}rgner, Volker and El Abed, Haikal},
  booktitle={2012 International conference on frontiers in handwriting recognition},
  pages={449--454},
  year={2012},
  organization={IEEE}
}

@inproceedings{liu2011casia,
  title={CASIA online and offline Chinese handwriting databases},
  author={Liu, Cheng-Lin and Yin, Fei and Wang, Da-Han and Wang, Qiu-Feng},
  booktitle={2011 International Conference on Document Analysis and Recognition},
  pages={37--41},
  year={2011},
  organization={IEEE}
}

@article{manjusha2019developing,
  title={On developing handwritten character image database for Malayalam language script},
  author={Manjusha, K and Kumar, M Anand and Soman, KP},
  journal={Engineering Science and Technology, an International Journal},
  volume={22},
  number={2},
  pages={637--645},
  year={2019},
  publisher={Elsevier}
}

@article{bartos2020multilingual,
  title={A Multilingual Handwritten Character Dataset: THE Dataset},
  author={Bartos, Gaye Edibo{\u{g}}lu and Ho{\c{s}}can, Ya{\c{s}}ar and Kauer, Andras and Hajnal, {\'E}va Nagyn{\'e}},
  journal={Acta Polytechnica Hungarıca},
  volume={17},
  number={9},
  year={2020},
  publisher={Budapest Tech}
}

@article{marti2002iam,
  title={The IAM-database: an English sentence database for offline handwriting recognition},
  author={Marti, U-V and Bunke, Horst},
  journal={International Journal on Document Analysis and Recognition},
  volume={5},
  number={1},
  pages={39--46},
  year={2002},
  publisher={Springer}
}

@mastersthesis{csekerci2007birlecsik,
  title={Birle{\c{s}}ik ve e{\u{g}}ik T{\"u}rk{\c{c}}e el yaz{\i}s{\i} tan{\i}ma sistemi},
  author={{\c{S}}ekerci, Murat},
  year={2007},
  school={Trakya {\"U}niversitesi Fen Bilimleri Enstit{\"u}s{\"u}}
}

@article{csekerci2006sozluk,
  title={S{\"o}zl{\"u}k kullanarak T{\"u}rk{\c{c}}e el yaz{\i}s{\i} tan{\i}ma},
  author={{\c{S}}ekerci, Murat and Kandemir, Rembiye},
  journal={Elektrik--Elektronik Bilgisayar--M{\"u}hendisli{\u{g}}i Sempozyum (ELECO 2006), Aral{\i}k},
  year={2006}
}

@article{ccapar2003turkish,
  title={A Turkish handprint character recognition system},
  author={{\c{C}}apar, Abdulkerim and Ta{\c{s}}demir, Kadim and K{\i}{\l}{\i}c, {\"O}zlem and G{\"o}kmen, Muhittin},
  booktitle={International Symposium on Computer and Information Sciences},
  pages={447--456},
  year={2003},
  organization={Springer}
}

@article{kim1996handwritten,
  title={Handwritten Korean character image database PE92},
  author={Kim, Dae-Hwan and Hwang, Young-Sup and Park, Sang-Tae and Kim, Eun-Jung and Paek, Sang-Hoon and BANG, Sung-Yang},
  journal={IEICE transactions on information and systems},
  volume={79},
  number={7},
  pages={943--950},
  year={1996},
  publisher={The Institute of Electronics, Information and Communication Engineers}
}

@article{kusetogullari2021digitnet,
  title={DIGITNET: a deep handwritten digit detection and recognition method using a new historical handwritten digit dataset},
  author={Kusetogullari, Huseyin and Yavariabdi, Amir and Hall, Johan and Lavesson, Niklas},
  journal={Big Data Research},
  volume={23},
  pages={100182},
  year={2021},
  publisher={Elsevier}
}

@article{hull1994database,
  title={A database for handwritten text recognition research},
  author={Hull, Jonathan J.},
  journal={IEEE Transactions on pattern analysis and machine intelligence},
  volume={16},
  number={5},
  pages={550--554},
  year={1994},
  publisher={IEEE}
}

@inproceedings{el2007ifn,
  title={The IFN/ENIT-database-a tool to develop Arabic handwriting recognition systems},
  author={El Abed, Haikal and Margner, Volker},
  booktitle={2007 9th International Symposium on Signal Processing and Its Applications},
  pages={1--4},
  year={2007},
  organization={IEEE}
}

@inproceedings{kleber2013cvl,
  title={Cvl-database: An off-line database for writer retrieval, writer identification and word spotting},
  author={Kleber, Florian and Fiel, Stefan and Diem, Markus and Sablatnig, Robert},
  booktitle={2013 12th international conference on document analysis and recognition},
  pages={560--564},
  year={2013},
  organization={IEEE}
}

@inproceedings{al2012quwi,
  title={QUWI: an Arabic and English handwriting dataset for offline writer identification},
  author={Al Maadeed, Somaya and Ayouby, Wael and Hassaine, Abdelaali and Aljaam, Jihad Mohamad},
  booktitle={2012 International Conference on Frontiers in Handwriting Recognition},
  pages={746--751},
  year={2012},
  organization={IEEE}
}

@article{rath2007word,
  title={Word spotting for historical documents},
  author={Rath, Toni M and Manmatha, Rudrapatna},
  journal={International Journal on Document Analysis and Recognition},
  volume={9},
  number={2-4},
  pages={139},
  year={2007},
  publisher={Citeseer}
}

@inproceedings{wuthrich2009language,
  title={Language model integration for the recognition of handwritten medieval documents},
  author={W{\"u}thrich, Markus and Liwicki, Marcus and Fischer, Andreas and Inderm{\"u}hle, Emanuel and Bunke, Horst and Viehhauser, Gabriel and Stolz, Michael},
  booktitle={2009 10th International Conference on Document Analysis and Recognition},
  pages={211--215},
  year={2009},
  organization={IEEE}
}

@inproceedings{viard1999ireste,
  title={The ireste on/off (ironoff) dual handwriting database},
  author={Viard-Gaudin, Christian and Lallican, Pierre Michel and Knerr, Stefan and Binter, Philippe},
  booktitle={Proceedings of the Fifth International Conference on Document Analysis and Recognition. ICDAR'99 (Cat. No. PR00318)},
  pages={455--458},
  year={1999},
  organization={IEEE}
}

@article{grosicki12008rimes,
  title={RIMES evaluation campaign for handwritten mail processing},
  author={Grosicki, Emmanu{\`e}le and Carre, Matthieu and Brodin, Jean-Marie and Geoffrois, Edouard},
  year={2008},
  publisher={Citeseer}
}

@inproceedings{fischer2011transcription,
  title={Transcription alignment of Latin manuscripts using hidden Markov models},
  author={Fischer, Andreas and Frinken, Volkmar and Forn{\'e}s, Alicia and Bunke, Horst},
  booktitle={Proceedings of the 2011 Workshop on Historical Document Imaging and Processing},
  pages={29--36},
  year={2011}
}

@inproceedings{serrano2010rodrigo,
  title={The RODRIGO Database.},
  author={Serrano, Nicol{\'a}s and Castro, Francisco and Juan, Alfons},
  booktitle={LREC},
  pages={19--21},
  year={2010}
}

@inproceedings{gatos2015grpoly,
  title={GRPOLY-DB: An old Greek polytonic document image database},
  author={Gatos, Basilis and Stamatopoulos, Nikolaos and Louloudis, Georgios and Sfikas, Giorgos and Retsinas, George and Papavassiliou, Vassilis and Sunistira, Fotini and Katsouros, Vassilis},
  booktitle={2015 13th international conference on document analysis and recognition (ICDAR)},
  pages={646--650},
  year={2015},
  organization={IEEE}
}

@article{beech2005differences,
  title={Do differences in sex hormones affect handwriting style? Evidence from digit ratio and sex role identity as determinants of the sex of handwriting},
  author={Beech, John R and Mackintosh, Isla C},
  journal={Personality and individual differences},
  volume={39},
  number={2},
  pages={459--468},
  year={2005},
  publisher={Elsevier}
}

@article{kusetogullari2020ardis,
  title={ARDIS: a Swedish historical handwritten digit dataset},
  author={Kusetogullari, Huseyin and Yavariabdi, Amir and Cheddad, Abbas and Grahn, H{\aa}kan and Hall, Johan},
  journal={Neural Computing and Applications},
  volume={32},
  number={21},
  pages={16505--16518},
  year={2020},
  publisher={Springer}
}

@article{cheddad2021shibr,
  title={SHIBR—The Swedish historical birth records: A semi-annotated dataset},
  author={Cheddad, Abbas and Kusetogullari, H{\"u}seyin and Hilmkil, Agrin and Sundin, Lena and Yavariabdi, Amir and Aouache, Mustapha and Hall, Johan},
  journal={Neural Computing and Applications},
  volume={33},
  pages={15863--15875},
  year={2021},
  publisher={Springer}
}

@article{yavariabdi2022cardis,
  title={Cardis: A swedish historical handwritten character and word dataset},
  author={Yavariabdi, Amir and Kusetogullari, Huseyin and Celik, Turgay and Thummanapally, Shivani and Rijwan, Sakib and Hall, Johan},
  journal={IEEE Access},
  volume={10},
  pages={55338--55349},
  year={2022},
  publisher={IEEE}
}

@article{toiganbayeva2022kohtd,
  title={KOHTD: Kazakh offline handwritten text dataset},
  author={Toiganbayeva, Nazgul and Kasem, Mahmoud and Abdimanap, Galymzhan and Bostanbekov, Kairat and Abdallah, Abdelrahman and Alimova, Anel and Nurseitov, Daniyar},
  journal={Signal Processing: Image Communication},
  volume={108},
  pages={116827},
  year={2022},
  publisher={Elsevier}
}

@article{inunganbi2021meitei,
  title={Meitei Mayek handwritten dataset: compilation, segmentation, and character recognition},
  author={Inunganbi, Sanasam and Choudhary, Prakash and Manglem, Khumanthem},
  journal={The Visual Computer},
  volume={37},
  number={2},
  pages={291--305},
  year={2021},
  publisher={Springer}
}

@inproceedings{he2016deep,
  title={Deep residual learning for image recognition},
  author={He, Kaiming and Zhang, Xiangyu and Ren, Shaoqing and Sun, Jian},
  booktitle={Proceedings of the IEEE conference on computer vision and pattern recognition},
  pages={770--778},
  year={2016}
}

@inproceedings{tan2019efficientnet,
  title={Efficientnet: Rethinking model scaling for convolutional neural networks},
  author={Tan, Mingxing and Le, Quoc},
  booktitle={International conference on machine learning},
  pages={6105--6114},
  year={2019},
  organization={PMLR}
}

@inproceedings{szegedy2016rethinking,
  title={Rethinking the inception architecture for computer vision},
  author={Szegedy, Christian and Vanhoucke, Vincent and Ioffe, Sergey and Shlens, Jon and Wojna, Zbigniew},
  booktitle={Proceedings of the IEEE conference on computer vision and pattern recognition},
  pages={2818--2826},
  year={2016}
}

@article{dosovitskiy2020image,
  title={An image is worth 16x16 words: Transformers for image recognition at scale},
  author={Dosovitskiy, Alexey and Beyer, Lucas and Kolesnikov, Alexander and Weissenborn, Dirk and Zhai, Xiaohua and Unterthiner, Thomas and Dehghani, Mostafa and Minderer, Matthias and Heigold, Georg and Gelly, Sylvain and others},
  journal={arXiv preprint arXiv:2010.11929},
  year={2020}
}

@inproceedings{touvron2021training,
  title={Training data-efficient image transformers \& distillation through attention},
  author={Touvron, Hugo and Cord, Matthieu and Douze, Matthijs and Massa, Francisco and Sablayrolles, Alexandre and J{\'e}gou, Herv{\'e}},
  booktitle={International conference on machine learning},
  pages={10347--10357},
  year={2021},
  organization={PMLR}
}

@article{bao2021beit,
  title={Beit: Bert pre-training of image transformers},
  author={Bao, Hangbo and Dong, Li and Piao, Songhao and Wei, Furu},
  journal={arXiv preprint arXiv:2106.08254},
  year={2021}
}

@ARTICLE{8698222,
  author={Griswold-Steiner, Isaac and Matovu, Richard and Serwadda, Abdul},
  journal={IEEE Transactions on Biometrics, Behavior, and Identity Science}, 
  title={Wearables-Driven Freeform Handwriting Authentication}, 
  year={2019},
  volume={1},
  number={3},
  pages={152-164},
  doi={10.1109/TBIOM.2019.2912401}}

@ARTICLE{11096608,
  author={Priya, Kumari and Adak, Chandranath and Anand, Shivam and Chattopadhyay, Soumi},
  journal={IEEE Transactions on Biometrics, Behavior, and Identity Science}, 
  title={Offline Signature Verification: Exploring Intra-Variability Across Time Intervals}, 
  year={2025},
  volume={7},
  number={4},
  pages={541-549},
  doi={10.1109/TBIOM.2025.3592880}}

\end{document}